\documentclass{article} 
\usepackage{iclr2027_conference,times}

\usepackage{amsmath,amsfonts,bm}

\def\eqref#1{equation~\ref{#1}}

\def\1{\bm{1}}

\DeclareMathAlphabet{\mathsfit}{\encodingdefault}{\sfdefault}{m}{sl}
\SetMathAlphabet{\mathsfit}{bold}{\encodingdefault}{\sfdefault}{bx}{n}

\usepackage{xltabular}
\usepackage{booktabs}
\usepackage{array}
\usepackage{float}
\usepackage{wrapfig}
\usepackage[colorlinks=true, linkcolor=blue, citecolor=blue, urlcolor=blue]{hyperref}
\usepackage{url}
\usepackage{subcaption}
\usepackage{amssymb}
\usepackage{graphicx}
\usepackage{booktabs}
\usepackage{multirow}
\usepackage{tabularx}
\usepackage{array}
\usepackage{amsthm}
\newtheorem{theorem}{Theorem}
\usepackage[table]{xcolor}

\title{Should SFT Prefer the Familiar? Diversity Collapse and Recovery via Model Merging}

\author{Nuoya Xiong \\
Machine Learning Department \\
Carnegie Mellon University \\
\texttt{nuoyax@andrew.cmu.edu} 
\And
Aarti Singh \\
Machine Learning Department \\
Carnegie Mellon University \\
\texttt{aarti@cs.cmu.edu} \\
}

\iclrfinalcopy
\begin{document}

\maketitle

\begin{abstract}
Supervised fine-tuning (SFT) is widely used for downstream adaptation and often serves as initialization for further reinforcement learning (RL). Recently, several methods have improved SFT by upweighting  tokens that are already familiar to the current policy. Some approaches such as DFT~\citep{wu2026generalization} prioritize high-probability tokens within external data, while some approaches train on self-generated trajectories, which naturally contain tokens that are familiar to the current model. Although these methods have good post-SFT performance, we empirically find that preferring familiar tokens in SFT can substantially reduce policy diversity and lead to worse subsequent RL performance.  We further show theoretically that such methods create a self-reinforcing dynamic that progressively contracts the model's effective support, causing the model to become overly concentrated and reduce the diversity. To mitigate this effect, we propose a simple recovery approach: merging the fine-tuned model with its pretrained base model before RL. This approach can restore diversity lost during fine-tuning while preserving the gains in post-SFT performance. Across multiple mathematical reasoning and code generation benchmarks, base-model merging consistently outperforms recent SFT variants and standard regularization approaches such as KL-divergence regularization, yielding improvements in both post-SFT accuracy and subsequent RL performance.
\end{abstract}

\section{Introduction}

Supervised fine-tuning (SFT) is one of the most widely used approaches for adapting pretrained language models to downstream tasks.  In modern post-training pipelines, the SFT checkpoint also serves as the starting point for further  reinforcement learning (RL). This gives SFT two distinct goals: it should produce a strong model on its own, while preserving enough diversity for the model to continue improving through RL.

Standard SFT minimizes token-level cross-entropy on fixed external demonstrations, assigning every target token the same explicit weight. Recent works have found that low-probability tokens can induce large noisy updates due to noisy  information caused by low-probability tokens in external data, and focusing on target tokens that the model already has high probability can be beneficial for SFT performance~\citep{wu2026generalization} and for mitigating catastrophic forgetting~\citep{chen2025retaining}. For example, DFT~\citep{wu2026generalization} and TALR~\citep{lin2026sft} assign larger weights to tokens with higher probabilities under the current model, while ProFit~\citep{liu2026profit} masks tokens below a probability threshold. RAFT~\citep{dong2023raft,xiong2025minimalist} and Iterative-SFT~\citep{chen2025retaining} implement the same preference at the data level by fine-tuning on self-generated responses, which naturally contain more tokens that already have high probability under the current model. These methods share a common trend: training more on familiar, high-probability tokens can improve SFT performance.

However, post-SFT performance is not the only objective: an SFT checkpoint should also support strong performance after subsequent RL. We find that the gains from preferring familiar tokens come with a huge and previously overlooked cost: \emph{diversity collapse}. Taking DFT~\citep{wu2026generalization} as an example, Figure~\ref{fig:sft-rl-diversity-teaser} reveals a clear trade-off. DFT achieves higher post-SFT accuracy but sharply reduces the diversity and decrease Pass@$8$. Hence, as shown in Figure~\ref{fig:sft-rl-diversity-teaser}, the improvement in DFT through RL is limited. In contrast, standard SFT achieves lower post-SFT accuracy but preserves the diversity and finally outperforms DFT after RL for both Pass@1 and Pass@8. We therefore ask:

\begin{figure*}[t]
    \centering
    \includegraphics[width=0.9\textwidth]{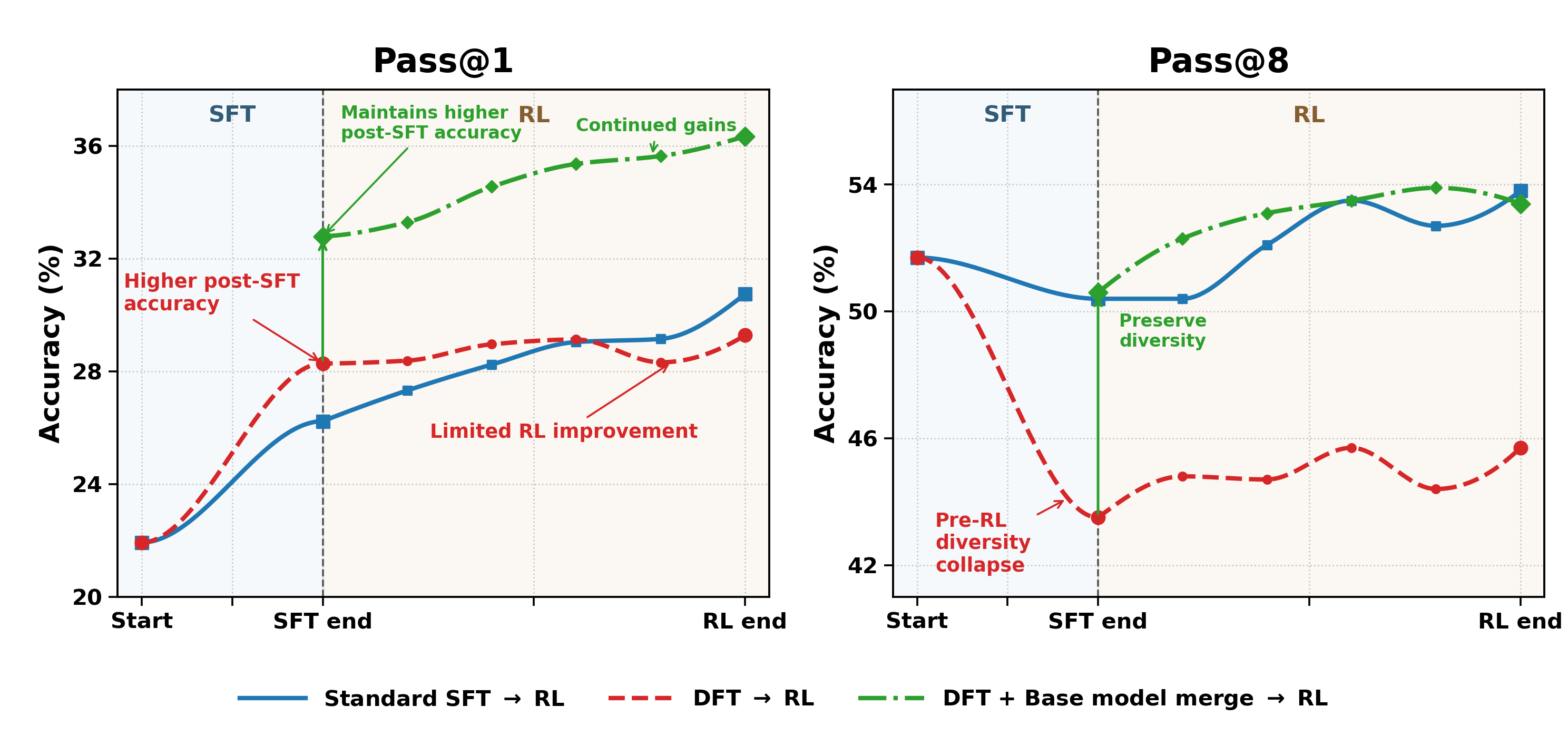}
    \caption{
        Diversity collapse and recovery in DFT, an SFT variant that favors high-probability tokens. We use Qwen3-4B-Base and report the average Pass@1 and Pass@8 accuracy over  OlympiadBench.
         DFT improves accuracy but leads to diversity collapse,
        limiting subsequent RL gains. Base model merging approach restores diversity
        while maintaining and even improving the high accuracy from DFT, enabling continued improvement
        during RL and best final performance.
    }
    \label{fig:sft-rl-diversity-teaser}
\end{figure*}
\begin{center}
\textit{Does preferring familiar tokens in SFT lead to diversity collapse and worse RL performance?} \\\textit{If so, how can we retain its accuracy benefits while preserving the model's ability to improve through subsequent RL?}
\end{center}

We first answer the former question empirically and theoretically. Empirically, we conduct experiments that continuously vary the degree of preference on familiar tokens, in three representative algorithms: DFT, ProFit and RAFT-style algorithm. As this preference becomes stronger, we observe a higher Pass@1 accuracy but consistently lower entropy and diversity, which also limits the gains from subsequent RL training. To explain these observations, we develop a unified theoretical framework that characterizes standard SFT and recent improvements over SFT that prefer the familiar tokens. Our analysis reveals a fundamental difference in the optimization dynamics. The standard SFT is driven toward matching the external data distribution and does not lead to a severe diversity collapse at the population level. In contrast, preferring familiar tokens that are already preferred by the current policy further increases their probability in subsequent updates, biasing the model away from the external data distribution used for fine-tuning. Within our framework, we show that many representative algorithms like DFT, ProFit and TALR reduce the effective support of the policy, leading to a substantial loss of policy diversity. This establishes that diversity collapse is a consequence of preferring familiar tokens during SFT.

Motivated by this understanding, we next investigate how to retain the accuracy benefits of preferring the familiar while mitigating diversity collapse. We identify a simple yet effective approach: 
merging the fine-tuned model with its pretrained base model before subsequent RL. The base model contains diversity that has been suppressed during fine-tuning, and merging it with the fine-tuned model can help to recover this lost diversity and significantly increase Pass@$k$. Moreover, the merged model can also achieve higher Pass@1, potentially by combining the task-specific capabilities from the fine-tuned model with the broader capabilities of the base model. Hence, the merged model consistently achieves the strongest performance over SFT and its variants, in both accuracy and subsequent RL performance on multiple math and coding benchmarks.

In summary, our main contributions are:
\begin{itemize}
\item We identify a previously underexplored trade-off in SFT methods that prefer familiar tokens: doing so improves immediate Pass@1 performance but induces substantial diversity collapse and degrades subsequent RL performance.

\item We empirically show that preferring familiar tokens is a key driver of diversity collapse: strengthening this preference across SFT variants consistently improves Pass@1 while reducing entropy and answer diversity, finally limiting the gains from subsequent RL training.

\item We provide a unified theoretical framework of standard SFT and recent variants where familiar tokens are preferred. While standard SFT is matching the external data distribution, we show that other variants progressively reduce the effective support of the policy.

\item We show that merging the fine-tuned model with its pretrained base model is a simple yet effective approach that can both retain the accuracy gains of recent SFT variants and also preserve room for subsequent RL improvement. Compared with many recent SFT variants and regularization approaches like KL-divergence regularization, base-model merging preserves and in some cases improves the accuracy gains obtained by preferring familiar tokens while recovering diversity and substantially improving subsequent RL performance.

\end{itemize}

\section{Related Works}

\paragraph{Supervised Fine-Tuning and Variants.}
Supervised Fine-Tuning (SFT) is one of the most common approaches for post-training language models. Given a fixed set of external demonstrations, standard SFT minimizes the token-level cross-entropy loss to imitate the target responses. Recent works have improved SFT from both the optimization and data perspectives. From the optimization perspective, a line of work makes the training objective more aware of the model's own distribution, for example by assigning larger weights to more familiar tokens or suppressing poorly supported ones~\citep{wu2026generalization,liu2026profit,lin2026sft,wang2026prift,zhang2026towards}, introducing additional regularization or uncertainty-aware weighting to mitigate distributional drift and forgetting~\citep{zhu2026anchored,diao2026entropy}, or deriving importance-weighted objectives from an RL or off-policy perspective~\citep{qin2025supervised,zhang2026good}. From the data perspective, GRAPE~\citep{zhang2026best} selects externally generated trajectories that are more likely under the target model, 
while self-improvement approaches like RAFT~\citep{dong2023raft}  and Iterative-SFT~\citep{chen2025retaining} repeatedly regenerate the training data from the model itself. 
We provide a more detailed discussion of these methods in Appendix~\ref{app:sft-variants}.

\paragraph{Diversity Collapse and Capability Preservation in Post-Training.}
Prior works have shown that continued or excessive SFT can improve immediate performance while reducing diversity or model plasticity.
Compared to them, our work investigates recent SFT variants that train on model-familiar tokens, and shows that such objectives can substantially accelerate diversity collapse even within a single epoch.  Previous works by \citet{yuan2025superficial,wu2025progress} observe diversity collapse and degraded out-of-domain generalization during iterative self-improvement. 
Our work further studies whether familiarity bias is a key driver of diversity collapse and whether merging only at the end can improve the diversity. Similar base model merging at the end has also been considered in earlier works~\citep{dang2025weight, liu2026rl,yuan2025superficial} that investigate mitigating excessive SFT. Diversity collapse has also been widely observed during RL itself, where rapidly decreasing policy entropy can limit exploration ~\citep{yu2026dapo,cui2025entropy,jiang2025rethinking,hao2026rethinking}, motivating methods that improve diversity or Pass@$k$ during RL~\citep{li2026choice,cui2025entropy,tajwar2026maximum,DBLP:journals/corr/abs-2510-14807}.

\section{Preliminaries}\label{seq: prelim}

\paragraph{Supervised Fine-Tuning}
A language model parameterized by $\theta$ defines a conditional distribution $\pi_\theta(y\mid x)=\prod_{t=1}^T \pi_\theta(y_t\mid x,y_{<t}),$ where $x$ is an input prompt and $y=(y_1,\ldots,y_T)$ is the corresponding response. We denote the pretrained model by $\pi_0$ and its fine-tuned version by $\pi_\theta$.
Given a supervised dataset $\mathcal{D}$ of prompt--response pairs $(x,y)$, 
Supervised Fine-Tuning (SFT) aims to minimize the negative log-likelihood
$$
\mathcal{L}_{\mathrm{SFT}}(\theta) = -\mathbb{E}_{(x,y)\sim\mathcal{D}}\left[\sum_{t=1}^{T}\log \pi_\theta(y_t\mid x,y_{<t})\right].
$$

\paragraph{Preference on Familiar Tokens in SFT.}
Several recent works improve SFT performance by training more on high-probability tokens under the current model. Some of them assign larger weights to high-probability target tokens, hence learning more from tokens already familiar to the current model.  We write this class of objectives as
\begin{align}
\mathcal{L}_\omega(\theta)
=
-\mathbb{E}_{(x,y)\sim\mathcal{D}}
\left[
\sum_{t=1}^{T}
\text{sg}(\omega_{\theta}(x,y_{\le t}))
\log \pi_\theta(y_t\mid x,y_{<t})
\right], \label{eq:indirect}
\end{align}
where $\omega_{\theta}$ is a detached weighting function computed from the current policy. Different algorithms correspond to different choices of $\omega_{\theta}$. For example, SFT uses $\omega_\theta=1$, DFT~\citep{wu2026generalization} sets $\omega_{\theta}=\pi_\theta(y_t\mid x,y_{<t})$, ProFit~\citep{liu2026profit} uses $\omega_{\theta}=\mathbb{I}\{\text{sg}(\pi_\theta(y_t\mid x,y_{<t})) \ge \tau\}$, TALR~\citep{lin2026sft} uses $\omega_{\theta}=\max\{\omega_{\min},\text{sg}(\pi_t^{1/\delta})\}$ and changes $\delta$ based on the batch loss. 

Some other works such as RAFT~\citep{dong2023raft} and Iterative-SFT~\citep{chen2025retaining} change the training data itself to address limited coverage and forgetting. Throughout this paper, we refer to iterative methods that perform SFT on filtered, self-generated responses as \emph{Iterative Rejection Sampling} (IRS).
 At iteration $k$, for a batch of $N$ prompts, responses are generated by the current policy:
$
y\sim\pi_{\theta_k}(\cdot\mid x).
$
The generated responses are then filtered according to reward to form the dataset $\mathcal{D}_k$ for iteration $k$. The model is then optimized on $\mathcal{D}_k$ using the standard SFT objective. 

Despite their different implementations, these two lines of work share a common preference: they prefer tokens already familiar to the current model. DFT, ProFit, and TALR do so explicitly by assigning greater relative weight to high-probability tokens, while IRS-style algorithms do so implicitly: tokens with high probability under the current policy are more likely to appear in its self-generated responses and thus to appear in the training data. As we show in the following sections, this shared tendency creates a self-reinforcing dynamic that increasingly concentrates the policy, ultimately leading to diversity collapse.


\section{Preferring Familiar Tokens Leads to Diversity Collapse}
\label{sec:on-policy-accuracy-diversity}
We study three different SFT variants that prefer the familiar tokens: continuous token reweighting in DFT, hard token filtering in ProFit, and training with self-generated data in IRS. Although they are different approaches, they all have more training signals placed on tokens  that are more familiar under the current policy. This allows us to test whether the observed diversity collapse is a common consequence of this familiarity-biased learning.
For DFT algorithm with $\omega_\theta=\pi_\theta(y_t\mid x,y_{<t})$ in Eq.~\ref{eq:indirect}, we combine the DFT and SFT objectives using a coefficient $\alpha$ to vary the strength of this preference:
\begin{align}
\omega_{\alpha,\theta}(y_t\mid x,y_{<t})=\alpha \cdot \pi_\theta(y_t\mid x,y_{<t}) + (1-\alpha) \cdot 1\label{eq: sftdft alpha}
\end{align}
and use $\omega_{\alpha,\theta}$ for token weights. The induced loss can also be regarded as a linear combination of the two losses $\mathcal{L}_{w_{\alpha}}(\theta)=\alpha \cdot \mathcal{L}_{\text{DFT}}(\theta)+(1-\alpha) \cdot \mathcal{L}_{\text{SFT}}(\theta)$.
A larger $\alpha$ indicates a stronger preference for familiar tokens, with $\alpha=0$ corresponding to pure SFT and $\alpha=1$ to pure DFT.
For ProFit algorithm with $\omega_{\tau,\theta}=\mathbb{I}\{\text{sg}(\pi_\theta(y_t\mid x,y_{<t}) \ge \tau\}$ in Eq.~\ref{eq:indirect}, we set $\tau \in \{0,0.05,0.1,0.3\}$, while $\tau=0$ corresponds to standard SFT. A larger $\tau$ places greater emphasis on familiar tokens.
For IRS with self-generated data~\citep{dong2023raft, yuan2025superficial,chen2025retaining}, at each stage, the current policy samples 16 responses for each of $N$ prompts. If any response is correct, we select one correct response as the training data point. The resulting filtered dataset is then used for the next optimization stage. Because tokens favored by the current policy are more likely to appear in its own rollouts, training on these responses implicitly learns more from familiar tokens. A smaller rollout interval $N$ refreshes the rollout policy more frequently, keeping the training data closer to the current model distribution and hence strengthening this preference. We vary $N$ to study how the strength of this preference affects the model.

We train Qwen2.5-Math-1.5B and Qwen2.5-3B on 10K samples from
NuminaMath-CoT~\citep{li2024numinamath} for all experiments. We evaluate them on the MATH-OAI test set.
For each problem, we sample 16 responses. 
We first measure performance before RL and after RL using Pass@1, and measure generation diversity with two metrics: \textit{mean rollout token entropy} and \textit{answer-category entropy}. Mean rollout
token entropy is the token entropy averaged over all
generated tokens and rollouts, which captures local uncertainty during
generation. Answer-category entropy measures answer-level diversity by computing the entropy of the final-answer distribution across 16 rollouts for each prompt and then averaging it over all prompts. In Appendix~\ref{app: pass8}, we also show that strengthening the preference on the familiar tokens generally decreases Pass@8. 

Across all three approaches, we observe the same pattern: strengthening the preference on the familiar token may improve pre-RL performance, but consistently reduces both the token-level entropy and the answer-category entropy, and also Pass@8 in Appendix~\ref{app: pass8}. As a result, the model benefits less from subsequent RL, and its initial performance advantage is largely erased by the end of training. The fact that the same phenomenon appears across all three approaches suggests that the diversity collapse is related to their shared preference for more familiar tokens.

\begin{figure*}[t]
    \centering

    \begin{subfigure}{\textwidth}
        \centering
        \includegraphics[width=\linewidth]{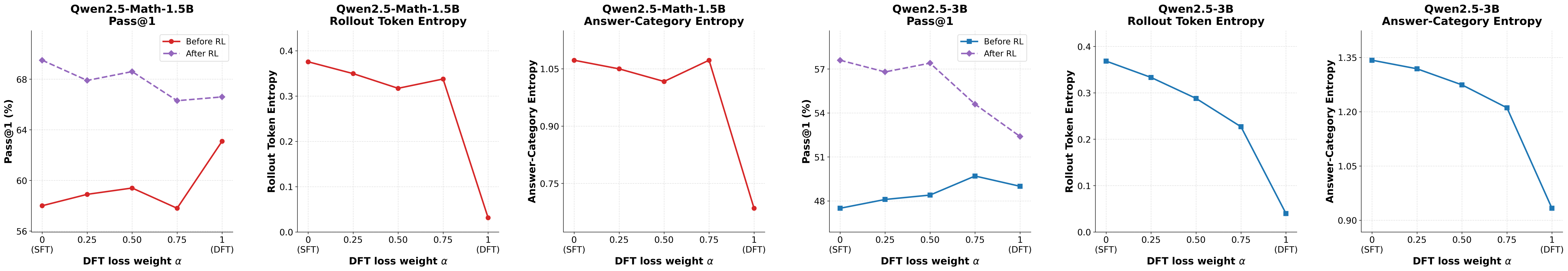}
        \caption{
            We interpolate between the SFT and DFT token weights using coefficient $\alpha$ in Eq.~\ref{eq: sftdft alpha}. A larger
            $\alpha$ indicates a stronger preference for familiar and high-probability tokens of the current model.
        }
        \label{fig:dftsft-accuracy-diversity}
    \end{subfigure}

    \begin{subfigure}{\textwidth}
        \centering
        \includegraphics[width=\linewidth]{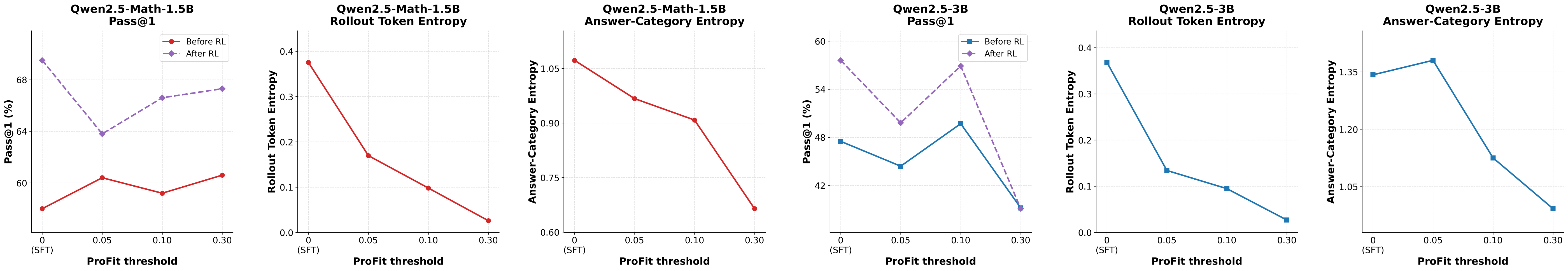}
        \caption{
            We vary the threshold $\tau$ in ProFit. A larger $\tau$ indicates a stronger preference for familiar and high-probability tokens of the current model.
        }
        \label{fig:profit-accuracy-diversity}
    \end{subfigure}

    \begin{subfigure}{\textwidth}
        \centering
        \includegraphics[width=\linewidth]{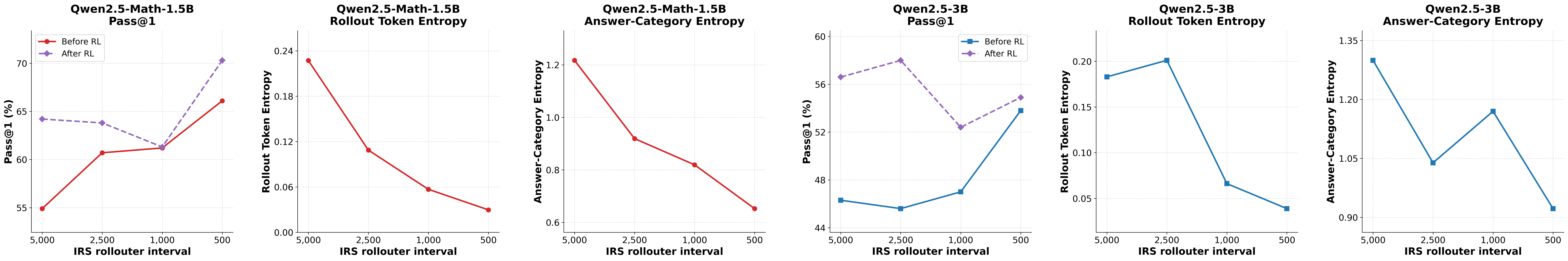}
        \caption{
            We vary the rollout
            interval in IRS. Smaller
            interval refreshes the rollout policy more frequently, making the training data potentially contain more tokens that are familiar to the current model.
        }
        \label{fig:opsft-accuracy-diversity}
    \end{subfigure}

    \caption{
        \textbf{Accuracy and diversity under varying strengths of
        preference on familiar tokens.}
        Stronger preference for familiar tokens generally improves
        Pass@1 accuracy while reducing output diversity and limiting
        subsequent RL improvement.
    }
    \label{fig:accuracy-diversity}
\end{figure*}

\section{Understanding Diversity Collapse}
\label{sec:theory}

We next study why preferring the familiar tokens in SFT can lead to diversity collapse. We let $K=|\mathcal{Y}|$, $\mu\in\Delta^K$ denote the external data distribution and $\pi _t\in\Delta^K$ the model distribution at iteration $t$. 
Standard SFT minimizes 
$\mathcal{L}_{\mathrm{SFT}}(\pi)=-\sum_{i=1}^K \mu_i\log \pi_i=
H(\mu)+D_{\mathrm{KL}}(\mu\|\pi).$
The unique population optimum of standard SFT is $\pi_{\mathrm{SFT}}^\star=\mu.$
Consequently,
the optimal solution of standard SFT matches the external data distribution. 




\paragraph{A Unified Framework for SFT Methods that Prefer Familiar Tokens.}
We next consider SFT methods that assign greater weight to tokens that are
already familiar to the current model. Let $\mu\in\Delta^K$ denote the external data distribution, and
parameterize the model distribution by logits $z_t\in\mathbb{R}^K$: $\pi_t=\operatorname{softmax}(z_t).$
The
general population weighted SFT objective at iteration $t$ is
$$\mathcal{L}(z,z_t)=-\sum_{i=1}^K \operatorname{sg}(q_{t,i})\log \pi_i(z),\qquad \pi(z)=\operatorname{softmax}(z),$$
where $\operatorname{sg}(\cdot)$ denotes stop-gradient, $q_t$ denotes the extra weights in SFT determined by the
current model distribution $\pi_t$. Based on Section~\ref{seq: prelim}, we can have $q_{t,i}=\mu_i \pi_{t,i}$ for DFT, $q_{t,i}=\mu_i\mathbf{1}\{\pi_{t,i}\ge \tau\}$ for ProFit, and $q_{t,i}=\mu_i \pi_{t,i}^{1/\delta}$ for TALR.
\paragraph{Diversity Collapse}
We now study why preferring familiar tokens leads to diversity collapse. Taking DFT $q_{t,i}=\mu_i \pi_{t,i}$ as an example.
The gradient evaluated at the current logits is
$$\left.\frac{\partial\mathcal{L}_{\mathrm{DFT}}(z,z_t)}{\partial z_i}\right|_{z=z_t}=\pi_{t,i}\left(\langle\mu,\pi_t\rangle-\mu_i \right).$$

Define the fixed objective $G(z)=-\left\langle\mu,\operatorname{softmax}(z)\right\rangle.$ Its gradient can be written as 
$$\frac{\partial G(z)}{\partial z_i}=\pi_i(z)\left(\langle\mu,\pi(z)\rangle-\mu_i\right).$$
Therefore, $\nabla_z \mathcal{L}_{\mathrm{DFT}}(z_t;z_t)=\nabla_zG(z_t),$
and DFT update is then equivalent to
\begin{align}z_{t+1}=z_t-\eta\nabla G(z_t).\label{eq: DFT update}\end{align}
Thus, the logit update of DFT is equivalent to gradient descent on the fixed objective $G$, whose minimizer corresponds to a one-hot distribution. Hence, this optimization converges to a one-hot solution and hence leads to diversity collapse.

\begin{theorem}[Diversity Collapse under DFT]
\label{thm:dft}
Suppose that the entries of $\mu$ are pairwise distinct, i.e. $\mu_i\neq\mu_j, \forall i\neq j.$ Let $z_0\in\mathbb{R}^K$, and consider the DFT update
$$z_{t+1,i}=z_{t,i}+\eta \pi_{t,i}\left(\mu_i-\langle\mu,\pi_t\rangle\right), \qquad \pi_t=\operatorname{softmax}(z_t).$$ 
If $0<\eta<4/5$, then there exists an index $j\in[K]$ such that $\pi_t\to e_j.$
\end{theorem}

The proof is provided in Appendix~\ref{app:dft-proof}. Intuitively, the gradient assigned to token
$i$ is proportional to its current probability $\pi_{t,i}$, so tokens that
are already familiar to the current model receive stronger updates, while
low-probability tokens receive progressively weaker learning signals. This
feedback drives the model distribution toward a vertex of the probability
simplex and eliminates its diversity. 
The same perspective also applies to other methods that prefer familiar tokens. Below, we provide an informal statement about theoretical guarantees of other algorithms. The formal statements and proofs are provided in Appendix~\ref{app:extended}.

\begin{theorem}[Informal]
Under some regularity conditions, optimization with the TALR with fixed $\delta < 1$
converges to a one-hot vector, while ProFit converges to a $k$-hot distribution, where $k$ is a constant independent of the vocabulary size.
\end{theorem}

\section{Base Model Merging}

\paragraph{Base-model merging.}
Section~\ref{sec:on-policy-accuracy-diversity} and Section~\ref{sec:theory} empirically and theoretically show that preferring familiar tokens in SFT, a phenomenon that exists in many previous SFT works, is a key driver of diversity collapse. In this section, we provide a simple yet effective recovery approach: merging the fine-tuned model back to the base model. 
Let $\theta_{\mathrm{base}}$ denote the parameters of the pretrained base model and $\theta_{\mathrm{ft}}$ denote the parameters of the fine-tuned model. In our main experiment, $\theta_{\mathrm{ft}}=\theta_{\mathrm{dft}}$ since DFT is a representative algorithm for preferring the familiar token. We construct a merged checkpoint by linearly interpolating their parameters:
\begin{equation*}
\theta_{\mathrm{merge}}
=0.5\theta_{\mathrm{ft}}
+
0.5\theta_{\mathrm{base}}.
\end{equation*}
We call this base model merging approach BMM.
As we will show later, this merging approach retains the performance gains acquired during fine-tuning while recovering the diversity that is lost by the preference for familiar tokens. Moreover, it is applied without additional training, providing a computationally efficient way to preserve room for subsequent RL improvement. This technique is also mentioned in WiSE-FT \citep{wortsman2022robust} to improve the robustness of fine-tuned model, and some works  \citep{dang2025weight,liu2026rl} also applied it to solve excessive SFT. In contrast, we investigate the effect of BMM in recent SFT variants that prefer familiar tokens. As in  Section~\ref{sec:main res}, we find that BMM is more effective for SFT variants than for standard SFT such as DFT and ProFit that upweight high-probability tokens, while preserving their accuracy gains. 
\paragraph{Baselines.}
We consider standard SFT and several representative variants, including DFT, TALR, and ProFit. We also compare against two standard regularization approaches for mitigating diversity collapse: KL-divergence regularization ASFT \citep{zhu2026anchored}, and entropy regularization (DFT-EntReg in Table~\ref{tab:qwen_pass1_pass8}). For KL regularization, we use the forward KL divergence, which has been shown to outperform its reverse KL \citep{zhu2026anchored}.
We further compare with the method that merges the standard SFT checkpoint with the base model (SFT+BMM), to study whether the benefits of BMM are more pronounced for models whose distributions have become overly concentrated.

\subsection{Main Results}\label{sec:main res}

\paragraph{Math Reasoning.}
\newcommand{\avgup}[1]{\textsuperscript{\textcolor{green!50!black}{+#1}}}
\newcommand{\avgdown}[1]{\textsuperscript{\textcolor{red!70!black}{-#1}}}
\newcommand{\avgzero}{}

\begin{table*}[t]
    \centering
    \caption{Pass@1 and Pass@8 accuracy (\%) on five mathematical reasoning benchmarks. Each entry is reported as Pass@1 / Pass@8. Among models except the base model, the best and second-best results within each model group are shown in bold and underlined, respectively.}
    \label{tab:qwen_pass1_pass8}
    \setlength{\tabcolsep}{3.8pt}
    \renewcommand{\arraystretch}{1.1}
    \resizebox{0.9\textwidth}{!}{%
    \begin{tabular}{llcccccc}
        \toprule
        Model & Method & AMC23 & AIME24 & AIME25 & MATH-OAI & OlympiadBench & Avg. \\
        \midrule
        \multirow{9}{*}{Qwen2.5-Math-1.5B}
          & Base & 29.2 / 72.7 & 5.0 / 22.5 & 2.3 / 11.4 & 38.4 / 81.4 & 21.6 / 48.6 & 19.30 / 47.32 \\
        \cmidrule(lr){2-8}
          & SFT & 30.5 / 64.1 & 4.2 / \underline{15.9} & 1.9 / 9.2 & 57.8 / 82.1 & 22.5 / 47.6 & 23.38 / 43.78 \\
          & DFT & 35.6 / 64.1 & \underline{7.1} / \textbf{16.0} & 1.2 / 7.2 & \underline{63.0} / 79.9 & \textbf{25.7} / 43.2 & \underline{26.52} / 42.08 \\
          & ASFT & \underline{35.9} / 62.0 & 4.0 / 14.9 & 3.3 / 10.0 & 60.6 / 82.3 & 24.6 / \underline{47.9} & 25.68 / 43.42 \\
          & DFT-EntReg & 30.9 / 61.5 & \textbf{8.5} / \underline{15.9} & 3.1 / 14.8 & 58.3 / 80.4 & 24.6 / 45.3 & 25.08 / 43.58 \\
          & ProFit & 33.9 / 64.9 & 6.2 / 11.7 & 2.7 / 14.0 & 59.0 / 81.3 & 24.0 / 46.2 & 25.16 / 43.62 \\
          & TALR & 34.8 / 60.2 & 6.7 / 13.3 & \underline{4.8} / \underline{17.1} & 61.0 / 80.8 & 24.5 / 46.2 & 26.36 / 43.52 \\
          & SFT+BMM & 30.2 / \underline{68.1} & 4.2 / 14.1 & 2.9 / 13.4 & 55.0 / \underline{84.0} & 22.3 / \textbf{48.7} & 22.92 / \underline{45.66} \\
          \rowcolor{gray!15}
          & DFT+BMM & \textbf{39.8} / \textbf{69.0} & 6.7 / 15.0 & \textbf{7.1} / \textbf{19.2} & \textbf{63.5} / \textbf{84.4} & \underline{25.2} / 46.8 & \textbf{28.46} / \textbf{46.88} \\
        \midrule
        \multirow{8}{*}{Qwen2.5-3B}
          & Base & 22.3 / 62.3 & 2.1 / 10.8 & 0.6 / 5.0 & 42.7 / 77.9 & 15.6 / 40.6 & 16.66 / 39.32 \\
        \cmidrule(lr){2-8}
          & SFT & 20.8 / 50.4 & 1.5 / 6.2 & 0.4 / 3.3 & 47.6 / \underline{74.2} & 16.0 / \underline{40.2} & 17.26 / 34.86 \\
          & DFT & 21.9 / 43.5 & 1.5 / 8.9 & 0.6 / 5.0 & 48.9 / 65.0 & 16.5 / 33.3 & 17.88 / 31.14 \\
          & ASFT & 21.6 / 52.9 & 1.7 / 9.8 & 1.0 / \underline{8.3} & 49.3 / 73.8 & 15.6 / 35.7 & 17.84 / 36.10 \\
          & DFT-EntReg & \textbf{26.9} / 56.9 & 2.3 / 9.2 & 0.2 / 1.7 & 48.6 / 70.6 & \underline{17.2} / 34.8 & \underline{19.04} / 34.64 \\
          & ProFit & 21.1 / 54.3 & \underline{2.7} / 9.9 & 1.2 / \underline{10.0} & 49.8 / 73.5 & 17.0 / 36.4 & 18.36 / 36.82 \\
            & TALR & 24.1 / 52.8 & 1.5 / 8.2 & \textbf{2.5} / \textbf{14.4} & \underline{50.3} / 72.5 & 16.5 / 35.5 & 18.98 / 36.68 \\
          & SFT+BMM & 23.6 / \textbf{61.9} & 1.9 / \underline{11.4} & \underline{1.5} / 7.4 & 48.1 / \textbf{77.4} & 16.5 / \underline{40.2} & 18.32 / \textbf{39.66} \\
          \rowcolor{gray!15}
          & DFT+BMM & \underline{26.7} / \underline{59.2} & \textbf{3.1} / \textbf{12.5} & 0.8 / 6.7 & \textbf{52.4} / \underline{74.2} & \textbf{20.9} / \textbf{40.8} & \textbf{20.78} / \underline{38.68} \\
        \midrule
        \multirow{9}{*}{Qwen3-1.7B-Base}
          & Base & 15.9 / 55.9 & 1.2 / 5.0 & 1.2 / 8.4 & 33.1 / 73.8 & 11.4 / 36.3 & 12.56 / 35.88 \\
        \cmidrule(lr){2-8}
          & SFT & 23.3 / 57.0 & 1.5 / 7.4 & 0.4 / 2.6 & 48.7 / 75.5 & 16.2 / 40.7 & 18.02 / 36.64 \\
          & DFT & 26.1 / 51.5 & 1.9 / 3.3 & 0.8 / 4.7 & 53.1 / 72.6 & 18.5 / 36.2 & 20.08 / 33.66 \\
          & ASFT & \underline{29.7} / \textbf{61.2} & \underline{2.9} / \underline{11.3} & 1.0 / 6.8 & \underline{54.2} / 78.7 & \underline{19.9} / 42.5 & \underline{21.54} / \underline{40.10} \\
          & DFT-EntReg & 28.6 / 58.3 & 2.1 / 9.6 & 0.8 / 5.9 & \underline{54.2} / 76.7 & 19.5 / 38.7 & 21.04 / 37.84 \\
          & ProFit & 23.6 / 55.0 & 2.1 / 11.2 & 0.8 / 4.7 & 52.4 / 76.3 & 19.3 / 38.7 & 19.64 / 37.18 \\
          & TALR & 28.0 / 56.2 & 1.5 / 8.9 & \underline{1.7} / 6.3 & 50.2 / 74.8 & 18.8 / 38.6 & 20.04 / 36.96 \\
          & SFT+BMM & 25.0 / 58.1 & \underline{2.9} / \textbf{14.3} & \textbf{2.1} / \textbf{9.2} & 47.4 / \underline{78.8} & 17.5 / \underline{43.5} & 18.98 / \textbf{40.78} \\
          \rowcolor{gray!15}
          & DFT+BMM & \textbf{32.7} / \underline{59.9} & \textbf{3.3} / 9.1 & 1.5 / \underline{7.7} & \textbf{57.8} / \textbf{79.9} & \textbf{22.5} / \textbf{43.7} & \textbf{23.56} / 40.06 \\
        \midrule
        \multirow{9}{*}{Qwen3-4B-Base}
          & Base & 32.8 / 69.1 & 7.9 / 22.2 & 6.9 / 22.2 & 45.2 / 85.9 & 21.9 / 51.7 & 22.94 / 50.22 \\
        \cmidrule(lr){2-8}
          & SFT & 32.2 / 68.4 & 3.5 / 12.5 & \underline{4.6} / \underline{17.6} & 59.6 / 82.2 & 26.2 / 50.4 & 25.22 / 46.22 \\
          & DFT & 33.1 / 57.8 & 6.7 / 14.2 & 1.7 / 9.8 & 63.7 / 76.8 & 28.3 / 43.5 & 26.70 / 40.42 \\
          & ASFT & 35.9 / 71.9 & \underline{7.7} / 18.4 & 4.4 / 12.9 & \underline{64.7} / 82.5 & \underline{30.1} / 49.7 & \underline{28.56} / 47.08 \\
          & DFT-EntReg & 35.0 / 65.0 & 6.0 / 12.6 & \underline{4.6} / 15.7 & 62.9 / 81.4 & 27.9 / 46.5 & 27.28 / 44.24 \\
          & ProFit & 34.4 / 68.5 & 6.5 / 16.5 & 2.5 / 11.8 & 62.8 / 82.2 & 27.9 / 48.3 & 26.82 / 45.46 \\
          & TALR & \underline{38.0} / 67.6 & 5.0 / 16.4 & 3.8 / 13.1 & 60.8 / 79.5 & 26.5 / 46.4 & 26.82 / 44.60 \\
          & SFT+BMM & 35.9 / \underline{76.1} & 6.9 / \textbf{19.9} & 2.7 / 14.0 & 58.9 / \textbf{86.3} & 26.5 / \textbf{53.1} & 26.18 / \underline{49.88} \\
          \rowcolor{gray!15}
          & DFT+BMM & \textbf{45.8} / \textbf{79.5} & \textbf{9.4} / \underline{19.3} & \textbf{6.7} / \textbf{22.7} & \textbf{69.7} / \underline{85.5} & \textbf{32.8} / \underline{50.6} & \textbf{32.88} / \textbf{51.52} \\
        \bottomrule
    \end{tabular}%
    }
\end{table*}

For math reasoning, we use four representative backbones, Qwen2.5-Math-1.5B, Qwen2.5-3B, Qwen3-1.7B-Base and Qwen3-4B-Base. We use a 10K-example subset of NuminaMath-CoT~\citep{li2024numinamath} as the training dataset, and use the default chat template and chain-of-thought prompts. For the KL and entropy regularization, we set the regularization coefficient to $0.05$. 
We evaluate the resulting models on five math benchmarks AMC 2023, AIME 2024, AIME 2025, MATH-OAI~\citep{hendrycks2021measuring} and OlympiadBench~\citep{he2024olympiadbench}. For each problem, we generate 16 responses at temperature 0.7 with a maximum completion length of 4096 tokens. Then, let $c$ denote the number of correct responses, we compute Pass@1 as $c/16$, and $\mathrm{Pass}@8
=
1-\binom{16-c}{8}/\binom{16}{8},
$
which gives the probability that at least one correct response appears among 8 samples. 

Table~\ref{tab:qwen_pass1_pass8} shows the Pass@1 and Pass@8 performance of DFT+BMM and all other baselines. As shown in the table, across all four models, DFT+BMM achieves the highest Pass@1 performance. For example, on Qwen3-1.7B-Base and Qwen3-4B-Base, DFT+BMM outperforms the strongest baseline by an average of 2.02 and 4.32 points respectively across the five benchmarks. These results suggest that base model merging can preserve and even improve the strong Pass@1 performance achieved by DFT by combining its Pass@1 gains with the basic capabilities of the base model. Moreover, DFT+BMM significantly increases Pass@8 relative to DFT and achieves competitive Pass@8 performance compared with standard SFT and the base model, suggesting that base-model merging mitigates the over-concentration induced by DFT.

\paragraph{Base Model Merging is More Effective for DFT than SFT.} 
We further compare the gains from 
\begin{wraptable}{r}{0.47\textwidth}
\vspace{-10pt}
\centering
\scriptsize
\caption{
Gains from base-model merging.
}
\label{tab:bmm_gain}
\vspace{-4pt}
\begin{tabular}{lcc|cc}
\toprule
& \multicolumn{2}{c|}{$\Delta_{\mathrm{BMM}}(\mathrm{SFT})$}
& \multicolumn{2}{c}{$\Delta_{\mathrm{BMM}}(\mathrm{DFT})$} \\
Backbone & P@1 & P@8 & P@1 & P@8 \\
\midrule
Qwen2.5-Math-1.5B & -0.46 & +1.88 & \textbf{+1.94} & \textbf{+4.80} \\
Qwen2.5-3B        & +1.06 & +4.80 & \textbf{+2.90} & \textbf{+7.54} \\
Qwen3-1.7B-Base        & +0.96 & +4.14 & \textbf{+3.48} & \textbf{+6.40} \\
Qwen3-4B-Base          & +0.96 & +3.66 & \textbf{+6.18} & \textbf{+11.10} \\
\midrule
Average           & +0.63 & +3.62 & \textbf{+3.63} & \textbf{+7.46} \\
\bottomrule
\end{tabular}
\vspace{-8pt}
\end{wraptable}
merging the base model into standard SFT
and DFT checkpoints. For algorithm A, we define $\Delta_{BMM}(\text{A})$ as the performance change induced by base-model merging, i.e., the performance gap between A+BMM and A. As shown in Table~\ref{tab:bmm_gain}, base-model merging
provides larger improvements when applied to DFT across all four backbones for both Pass@1 and Pass@8. On average, merging improves DFT by
3.63/7.46 points in Pass@1/Pass@8, compared with 0.63/3.62 points for
standard SFT. This consistently larger gain on DFT shows that familiarity-biased fine-tuning induces stronger
over-concentration, and therefore leaves greater room for base-model merging
to recover the suppressed capabilities and diversity.

\begin{figure*}[t]
    \centering

    \includegraphics[width=\textwidth]{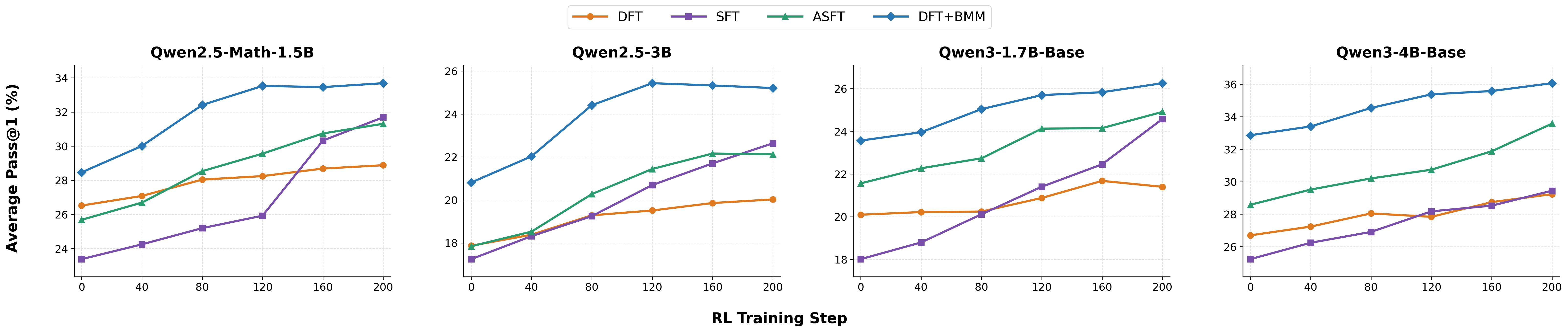}

    \caption{
    RL performance of DFT+BMM and representative baselines across four models.
    Performance is averaged over AIME24, AIME25, AMC23, MATH-OAI, and OlympiadBench.
    }
    \label{fig:rl-performance-1x4}
\end{figure*}

\paragraph{Better Initialization for RL.}
Besides Pass@1 and Pass@8, we further study whether the checkpoints lead to better RL performance. We use the GRPO algorithm~\citep{shao2024deepseekmath} on the training set with learning rate $10^{-6}$ and train for 200 steps.
Figure~\ref{fig:rl-performance-1x4} compares the RL learning curves of DFT+BMM with representative baselines SFT, DFT, and ASFT. Although DFT begins with relatively strong performance due to its preference for familiar tokens, its reduced diversity leaves limited room for improvement during RL, ultimately resulting in worse final performance than standard SFT. ASFT mitigates this issue through KL regularization and achieves larger RL gains. Notably, DFT+BMM combines DFT's strong initial performance with better diversity from the base model. As shown in Figure~\ref{fig:rl-performance-1x4}, compared to DFT, DFT+BMM not only provides a stronger initialization but also achieves larger subsequent RL gain. As a result, it achieves the strongest subsequent RL performance. The results of the final checkpoint on each benchmark are provided in Appendix~\ref{app:rl performance}.

\newcommand{\opsftavgup}[1]{\textsuperscript{\textcolor{green!50!black}{+#1}}}
\newcommand{\opsftavgdown}[1]{\textsuperscript{\textcolor{red!70!black}{-#1}}}

\paragraph{Code Generation.}
\begin{table*}[t]
    \centering
    \caption{Pass@1 accuracy (\%) of two models before and after
    GRPO training on code-generation benchmarks.  Bold
    and underlined values denote the best and second-best results
    respectively.}
    \label{tab:qwen25_coder_grpo_pass1}

    \begin{subtable}[t]{0.48\textwidth}
    \centering
    \caption{Before RL}
    \label{tab:qwen25_coder_before_rl}
    \fontsize{7pt}{8pt}\selectfont
    \setlength{\tabcolsep}{1.8pt}
    \renewcommand{\arraystretch}{0.95}
    \begin{tabularx}{0.9\linewidth}{
        @{}>{\raggedright\arraybackslash}X*{5}{c}@{}
    }
        \toprule
        Method & HE & HE+ & MBPP & MBPP+ & Avg. \\
        \midrule

        \multicolumn{6}{@{}l}{\textit{Qwen2.5-Coder-1.5B}} \\
        SFT
          & 58.88 & 53.05 & 71.48 & 61.95 & 61.34 \\
        DFT
          & 62.73 & \underline{56.48}
          & \underline{73.33} & 62.63
          & \underline{63.79} \\
        ASFT
          & \underline{63.03} & 55.79
          & 72.87 & \underline{62.96}
          & 63.66 \\
        SFT + BMM
          & 62.27 & 55.68 & 72.45 & 62.60 & 63.25 \\
        \rowcolor{gray!15}
        DFT + BMM
          & \textbf{66.77} & \textbf{59.68}
          & \textbf{75.60} & \textbf{65.31}
          & \textbf{66.84} \\

        \midrule
        \multicolumn{6}{@{}l}{\textit{Qwen2.5-Coder-3B}} \\
        SFT
          & 70.96 & 64.63 & 75.26 & 65.66 & 69.13 \\
        DFT
          & 70.39 & 63.45 & 76.65 & 66.01 & 69.13 \\
        ASFT
          & \underline{71.91} & 65.09
          & \underline{77.20} & \underline{66.34}
          & \underline{70.13} \\
        SFT + BMM
          & 71.61 & \underline{65.59}
          & 75.28 & 65.26 & 69.43 \\
        \rowcolor{gray!15}
        DFT + BMM
          & \textbf{74.77} & \textbf{68.52}
          & \textbf{79.53} & \textbf{68.42}
          & \textbf{72.81} \\

        \bottomrule
    \end{tabularx}
\end{subtable}%
    \hspace{0.02\textwidth}%
    \begin{subtable}[t]{0.48\textwidth}
        \centering
        \caption{After RL}
        \label{tab:qwen25_coder_after_rl}
        \fontsize{7pt}{8pt}\selectfont
        \setlength{\tabcolsep}{1.8pt}
        \renewcommand{\arraystretch}{0.95}
        \begin{tabularx}{\linewidth}{
            @{}>{\raggedright\arraybackslash}X*{5}{c}@{}
        }
            \toprule
            Method & HE & HE+ & MBPP & MBPP+ & Avg. \\
            \midrule
            \multicolumn{6}{@{}l}{\textit{Qwen2.5-Coder-1.5B}} \\
            SFT + GRPO
              & 66.69
              & 58.73
              & 74.12
              & 63.49
              & 65.76 \\
            DFT + GRPO
              & 65.70
              & 58.80
              & 74.69
              & 63.33
              & 65.63 \\
            ASFT + GRPO
              & 67.80
              & 59.87
              & 75.28
              & 64.29
              & 66.81 \\
            SFT + BMM + GRPO
              & \underline{68.22}
              & \underline{61.66}
              & \underline{75.40}
              & \underline{64.77}
              & \underline{67.51} \\
            \rowcolor{gray!15}
            DFT + BMM + GRPO
              & \textbf{70.66}
              & \textbf{64.37}
              & \textbf{77.43}
              & \textbf{65.71}
              & \textbf{69.54} \\
            \midrule 
\multicolumn{6}{@{}l}{\textit{Qwen2.5-Coder-3B}} \\
SFT + GRPO
  & 74.24 & 67.53
  & 77.63 & 67.18
  & 71.64 \\
DFT + GRPO
  & 73.21 & 65.74
  & 78.04 & 66.85
  & 70.96 \\
ASFT + GRPO
  & 74.58 & 67.07
  & \underline{78.90} & 66.48
  & 71.76 \\
SFT + BMM + GRPO
  & \underline{74.66} & \underline{68.37}
  & 78.87 & \textbf{68.40}
  & \underline{72.57} \\
\rowcolor{gray!15}
DFT + BMM + GRPO
  & \textbf{76.71} & \textbf{71.00}
  & \textbf{80.39} & \underline{68.39}
  & \textbf{74.12} \\
\bottomrule
\end{tabularx}
\end{subtable}
    \vspace{-0.8em}
\end{table*}
For code generation, we use Qwen2.5-Coder-1.5B and Qwen2.5-Coder-3B as our base models. We use 10K samples of OpenCodeInstruct~\citep{ahmad2025opencodeinstruct} as the SFT training dataset. The KL regularization coefficient is $0.05$. We evaluate the resulting models on HumanEval~\citep{chen2021evaluating}, HumanEval+~\citep{liu2023your}, MBPP~\citep{austin2021program}, and MBPP+~\citep{liu2023your}. We compute Pass@1 and Pass@8 as same as math reasoning task. For subsequent RL, we use GRPO and train for 400 steps with learning rate $1\times 10^{-6}$ on 
KodCode-Light-RL-10K~\citep{xu2025kodcode}. The experiment details are provided in Appendix~\ref{app:detail}.

\paragraph{BMM Improves Diversity over DFT.}
We examine whether BMM alleviates the diversity collapse induced by DFT
using answer category entropy and rollout token entropy as 
\begin{wrapfigure}{r}{0.43\textwidth}
    \vspace{-10pt}
    \centering
    \includegraphics[width=\linewidth]{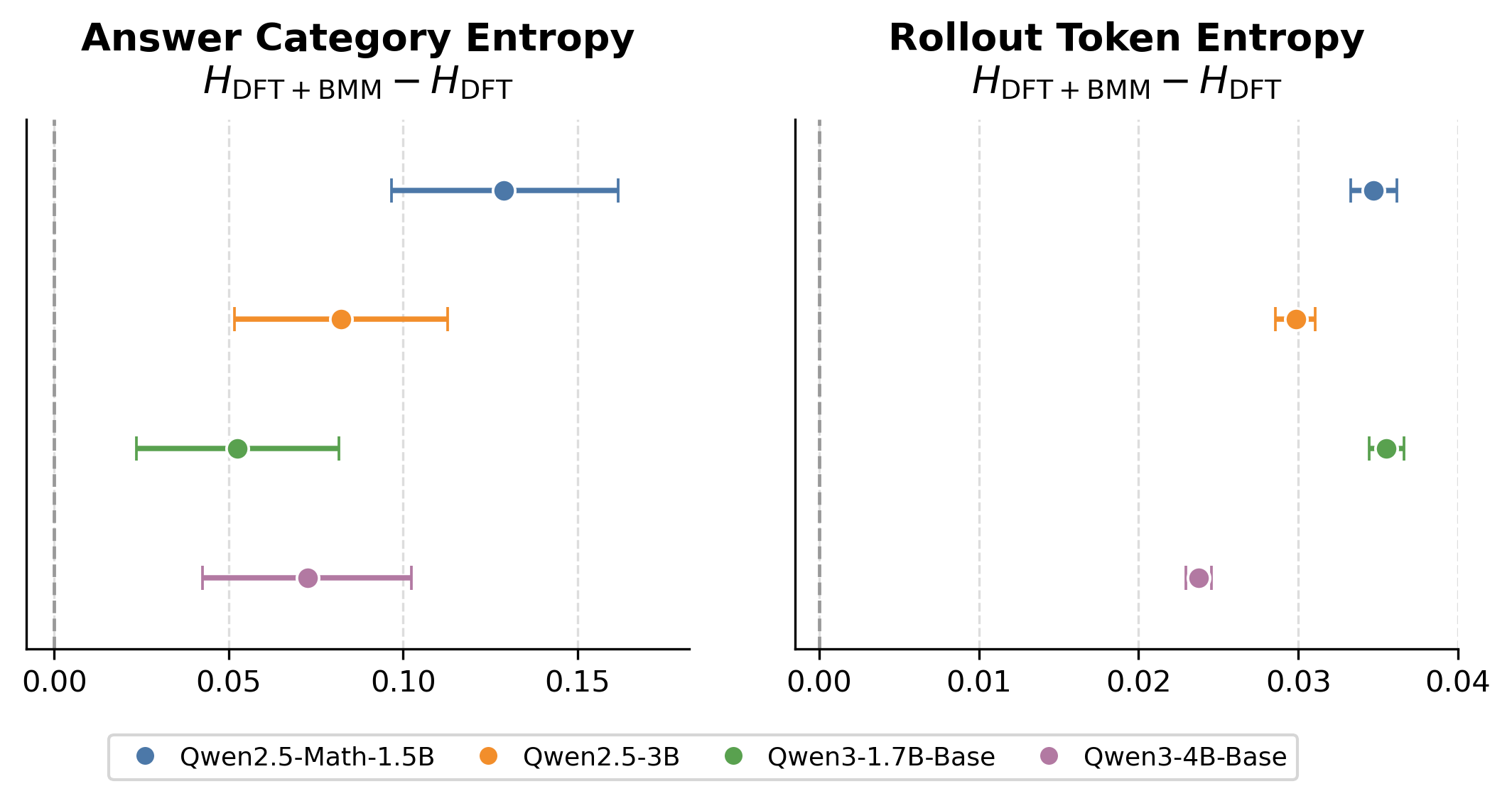}
    \caption{
Diversity gain from BMM.
Points show the averaged entropy difference
$H_{\mathrm{DFT+BMM}}-H_{\mathrm{DFT}}$ over all examples from
five benchmarks. Bars denote 95\% paired bootstrap confidence intervals.
}
    \label{fig:category_entropy}
    \vspace{-10pt}
\end{wrapfigure}
two metrics. For each model, we compute the paired difference
between DFT+BMM and DFT on each prompt. We estimate uncertainty using paired bootstrap resampling over all prompts across the five math benchmarks.
As shown in Figure~\ref{fig:category_entropy}, DFT+BMM consistently
increases both answer-category entropy and rollout token entropy across
all four models. Moreover, all paired 95\% confidence intervals lie
above zero. These results show that BMM yields statistically significant increases
in both entropy metrics.
\vspace{-1em}

\begin{figure*}[t]
    \includegraphics[width=1.0\textwidth]{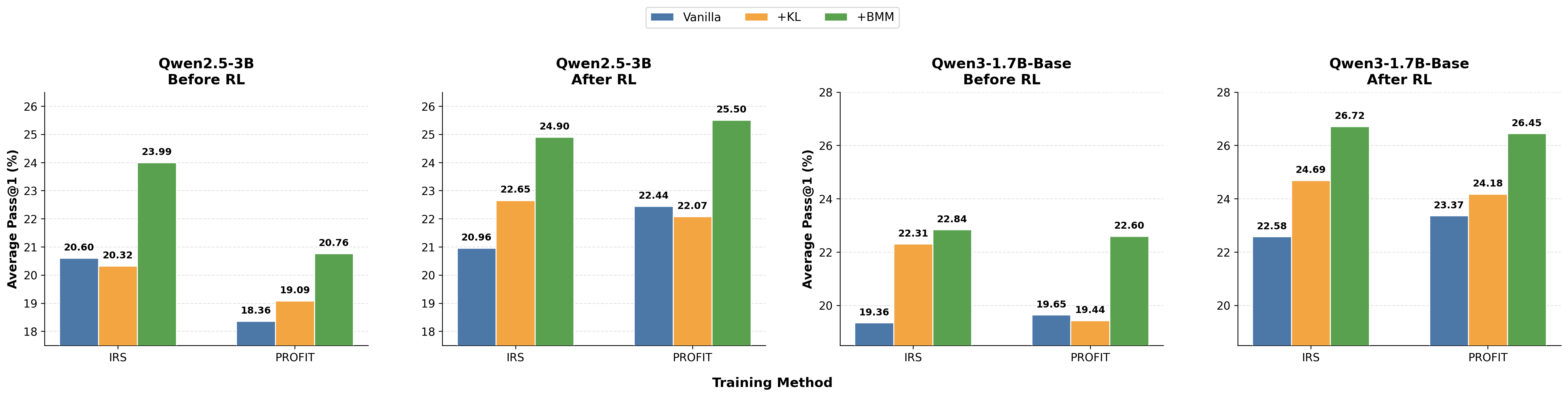}
    \caption{
        Pass@1 performance of ProFit and IRS before and after RL under three variants: the original method, KL regularization, and BMM. 
    }
    \label{fig: profit irs}
\end{figure*}

\paragraph{Model Merging Works Well across Different Methods.}
We show that BMM works well for other variants that prefer familiar tokens in SFT. We consider ProFit with threshold $\tau=0.1$ and IRS with rollout interval $N=500$, and compare the original method with BMM and KL regularization. Figure~\ref{fig: profit irs} show that BMM outperforms other two baselines.

In Appendix~\ref{app:additional exp}, we provide additional ablations on the KL regularization strength and learning rate. We also compare DFT+BMM against DFT with early stopping, to examine whether the gains from BMM can be explained simply by avoiding excessive fine-tuning. In addition, we  study the sensitivity of the model-merging coefficient. We also compare merging DFT with the base model against merging DFT with an SFT checkpoint, to investigate whether the SFT checkpoint can provide a better merge partner and further improve performance.

\section{Conclusion}

We study the effect of preferring familiar tokens in supervised fine-tuning, which is very common in recent SFT variants~\citep{wu2026generalization,liu2026profit,lin2026sft}. Even though they improve immediate performance, we find that this preference can significantly lead to diversity collapse and limit further improvement through RL. Our theoretical analysis also shows that this preference progressively concentrates the learned policy.
To mitigate this problem, we propose merging the fine-tuned model with its pretrained base model. Comprehensive experiments show that base-model merging preserves or improves Pass@1 performance while improves diversity over the original method and enabling stronger subsequent RL performance. More broadly, our results suggest that diversity collapse should be regarded as a key diagnostic when evaluating improvements of SFT, ensuring that improvements in immediate performance are not achieved by over-concentrating.

\newpage
\section*{AI Use Statement}
In this work, we used generative AI tools for checking the grammar, help write some supporting code (with human), and generating feedback about the manuscript. We have not used generative AI tools for ideation, proposing research method or designing the main experiments. We take responsibility for the final content of this work, including text, claims, or artifacts produced with the aid of generative AI.
\section*{Reproducibility statement}
We have made every effort to ensure that the results presented in this paper are reproducible. Relative codes are provided in the supplementary material.  The experiment setup and training configurations are also provided in Appendix~\ref{app:detail}.
\bibliographystyle{apalike}
\bibliography{iclr2027/iclr2027_conference}

\newpage

\appendix

\section{Related Works and Discussions}\label{app:related}
\subsection{Detailed Discussion of SFT Variants}
\label{app:sft-variants}

\paragraph{Token-level and trajectory-level reweighting.}
A recent line of work modifies standard SFT by assigning non-uniform weights to supervised tokens according to the model's predictive distribution. DFT~\citep{wu2026generalization} derives standard SFT from an RL perspective and observes that its gradient implicitly places disproportionately large updates on low-probability target tokens. To rectify this effect, DFT multiplies each token-level cross-entropy loss by the detached probability of the target token under the current model,
thereby placing relatively more emphasis on tokens that are already supported by the model. ProFit~\citep{liu2026profit} arrives at a related design from the perspective of the one-to-many nature of language: it argues that high-probability tokens are more likely to capture the core reasoning structure, whereas many low-probability tokens correspond to replaceable surface expressions, and therefore selectively masks low-probability tokens during SFT. TALR~\citep{lin2026sft} similarly downweights difficult tokens, but derives its weighting rule through a constrained optimization formulation. Its token weights are approximately proportional to $\pi_\theta(y_t\mid x,y_{<t})^{1/\delta}$, together with a lower-bound constraint to prevent very hard tokens from receiving vanishing weights.

These methods compute token weights from the model being optimized, causing the weighting signal itself to evolve during training. PriFT~\citep{wang2026prift} highlights that such online reweighting can introduce a self-reinforcing dynamic, since familiar tokens receive increasingly larger weights. Instead, PriFT computes token-level support using a frozen pretrained model and uses this fixed distribution $\omega_\theta = \pi_{\text{base}}(y_t\mid x,y_{<t})$. ASFT~\citep{zhu2026anchored} addresses a related issue from a regularization perspective. Building on DFT, it observes that probability-based online reweighting can induce progressive distributional drift and augments the objective with a forward-KL anchoring term to keep the fine-tuned policy close to a reference distribution. EAFT~\citep{diao2026entropy} considers not only the probability of the token but also the uncertainty of the token. It identifies low-probability but low-entropy tokens as ``confident conflicts"  and uses token entropy as a gating signal to suppress updates on such conflicts. 

There are also some works study whether we can assign trajectory-level weights or use different data resources for each trajectory in the data pool. 
iw-SFT~\citep{qin2025supervised} derives an importance-weighted variant of SFT that reweight the training trajectories. 
GRAPE~\citep{zhang2026best} considers settings where multiple candidate responses are available for each instruction and selects the response assigned the highest likelihood by the target model before performing standard SFT. 
\citep{DBLP:journals/corr/abs-2603-04964} replays the data in the pre-training phase and show that the replay data can help improve the model's performance.

\paragraph{Self-generated and on-policy training.}
A more direct way to align the training distribution with the model and training more on familiar tokens is to generate training data from the model itself. RAFT~\citep{dong2023raft} iteratively samples multiple responses from the current model, ranks or filters them using a reward signal, and fine-tunes the model on the selected responses before generating a new batch with the updated policy. Consequently, the training data is periodically refreshed as the policy changes. Similarly, \citet{chen2025retaining} study the role of on-policy, i.e., self-generated data in catastrophic forgetting and introduce Iterative-SFT, which repeatedly regenerates training responses from the latest model. They find that such approximately on-policy SFT substantially reduces forgetting compared with SFT on fixed external demonstrations.

\section{Proofs for Section~\ref{sec:theory}}
\label{app:theory-proofs}

\subsection{Proof of Theorem~\ref{thm:dft}}
\label{app:dft-proof}

Recall the fixed objective
$
G(z)=-\left\langle
\mu,\operatorname{softmax}(z)
\right\rangle.
$
Let
$
\pi(z)=\operatorname{softmax}(z)$.
The gradient of $G$ can be written as 
$$
\frac{\partial G(z)}{\partial z_i}=-\pi_i(z)\bigl(\mu_i+G(z)\bigr).
$$
Therefore, by Eq.~\ref{eq: DFT update}, the DFT update can be written as
$$
z_{t+1}=z_t-\eta\nabla G(z_t).
$$

We first establish that $G$ is globally smooth. Let $g(z)=-\nabla G(z).$
A direct calculation gives
$$\nabla^2 G(z)=-\operatorname{diag}(g(z))+g(z)\pi(z)^\top+\pi(z)g(z)^\top.$$
Since $\mu\in\Delta^K$,
$$|g_i(z)|=\pi_i(z)|\mu_i+G(z)|\le \pi_i(z)(1-\pi_i(z))\le \frac{1}{4}.$$
Moreover,
$\|g(z)\|_2\le \|g(z)\|_1\le 1, $ and $
\|\pi(z)\|_2\le 1.$
It follows that
$$\|\nabla^2 G(z)\|_{\mathrm{op}}\le \frac14+2<\frac52.$$
Thus, the function $G$ is $L$-smooth with
$L=5/2$. Now for $0<\eta<2/L=4/5$, the standard descent lemma yields
$$G(z_{t+1})\le G(z_t)-\eta\left(1-\frac{L\eta}{2}\right)\|\nabla G(z_t)\|_2^2.$$
Because $G$ is bounded below, summing this inequality over
$t$ gives
$$\sum_{t=0}^{\infty}\|\nabla G(z_t)\|_2^2<\infty,$$
and hence 
$$\|\nabla G(z_t)\|_2\to 0.$$

Since the sequence $\{\pi_t\}$ is bounded, it
has at least one convergence point. Let $\bar p$ be any such
convergence point. By continuity of the gradient,
$$\bar \pi_i\left(\mu_i-\langle\mu,\bar p\rangle\right)=0,\qquad\forall i\in[K].$$
Consequently, every index in the support of $\bar p$ must satisfy
$$\mu_i=\langle\mu,\bar p\rangle.$$
Since the entries of $\mu$ are pairwise distinct, the support of
$\bar p$ contains only one index. Therefore, every convergence point
of $\{\pi_t\}$ is a vertex of the probability simplex:
$\bar p\in\{e_1,\ldots,e_K\}.$

Finally, since
$\|z_{t+1}-z_t\|_2=\eta\|\nabla G(z_t)\|_2\to 0$
and softmax is Lipschitz, we also have
$$\|\pi_{t+1}-\pi_t\|_2\to 0.$$
Hence, the set of convergence points of a bounded sequence is connected. Because the convergence points 
only contain one-hot vector which is disconnected, this set must only contain a single point. Hence,
there exists $j\in[K]$ such that $$\pi_t\to e_j.$$
\qed

\section{Extensions to Other Methods that Prefer the Familiar}
\label{app:extended}

We next analyze TALR~\citep{lin2026sft} and ProFit~\citep{liu2026profit}. These methods implement the preference for
familiar outputs in different ways: TALR continuously reweights token
probabilities, and ProFit removes low-probability tokens from the training data.
Recall that $$\mathcal{L}_t(z)=-\sum_{i=1}^K \operatorname{sg}(q_{t,i})\log \pi_i(z),\qquad \pi(z)=\operatorname{softmax}(z),$$
and $q_{t,i}$ for different approaches can be written as 
$$q_{t,i}=
\begin{cases}
\mu_i \pi_{t,i}^{1/\delta},
& \text{TALR}\\[3pt]
\mu_i\mathbf{1}\{\pi_{t,i}\ge \tau\},
& \text{ProFit}\\[3pt]
\end{cases}
$$

\subsection{TALR}
In this subsection, we analyze TALR algorithm. In fact, the TALR algorithm uses batch loss to dynamic adjust $\tau$ and also adds a floor gate parameter $\omega_{\min}$ in practice. For the theoretical simplicity, we only consider $q_{t,i}=\mu_i \pi_{t,i}^{1/\delta}.$
Let
$\gamma=\frac{1}{\delta}.$
When $\delta<1$, we have $\gamma>1$. The weighted SFT loss at iteration
$t$ is
$$\mathcal{L}^{\mathrm{TALR}}_t(z)=-\sum_{i=1}^K \mu_i\operatorname{sg}\!\left(\pi_{t,i}^{\gamma}\right)
\log \pi_i(z).$$
Its gradient at $z=z_t$ is
$$\left.\frac{\partial\mathcal{L}^{\mathrm{TALR}}_t(z)}
{\partial z_i}
\right|_{z=z_t}=\left(\sum_{j=1}^K \mu_j \pi_{t,j}^\gamma\right) \pi_{t,i}-\mu_i \pi_{t,i}^{\gamma}.$$
The corresponding logit update is therefore
$$z_{t+1,i}=z_{t,i}+\eta\left(\mu_i \pi_{t,i}^{\gamma}-\left(\sum_{j=1}^K \mu_j \pi_{t,j}^\gamma\right) \pi_{t,i}\right).$$

Define the objective
$G_\gamma(z)=-\frac{1}{\gamma}\sum_{i=1}^K \mu_i \pi_i(z)^\gamma.$
Its gradient satisfies
$$\frac{\partial G_\gamma(z)}{\partial z_i}=-\mu_i \pi_i(z)^\gamma+\pi_i(z)\left(\sum_{j=1}^K\mu_j\pi_j(z)^\gamma\right).$$
Thus, TALR is equivalent to gradient descent on $ G_\gamma$:
$$z_{t+1}=z_t-\eta\nabla G_\gamma(z_t).$$

\begin{theorem}[Diversity Collapse under TALR]
\label{thm:talr-collapse}
Suppose that $\mu_i>0$ for every $i$ and $\mu_i \neq \mu_j$ for any $i,j \in [K]$, $\delta<1$, and let
$\gamma=1/\delta>1$. Consider the TALR update with $0<\eta<\frac{4}{6\gamma-1}.$
If the trajectory does not converge to a unique global maximum
of $ G_\gamma$, then there exists $j\in[K]$ such that
$$\pi_t\to e_j.$$
\end{theorem}

\begin{proof}
Recall that
$$G_\gamma(z)=-\frac{1}{\gamma}\sum_{i=1}^K\mu_i \pi_i(z)^\gamma,\qquad \pi(z)=\operatorname{softmax}(z),$$
and that the TALR update is equivalent to gradient descent:
$$z_{t+1}=z_t-\eta\nabla G_\gamma(z_t).$$

We first derive the smoothness constant for $G_\gamma$. Define
$$a_i=\mu_i \pi_i^\gamma,\qquad Q=\sum_{i=1}^K a_i, \qquad h_i=a_i-Q\pi_i.$$
A direct calculation gives
$$\nabla^2G_\gamma(z)=-\gamma\left[\operatorname{diag}(h)-h\pi ^\top-\pi h^\top\right]-(\gamma-1)Q\left[\operatorname{diag}(\pi)-\pi \pi ^\top
\right].$$
Since $h_i=\pi_i\left(\mu_i \pi_i^{\gamma-1}-Q\right)$
where both $\mu_i \pi_i^{\gamma-1}$ and $Q$ lie in $[0,1]$, we have
$$|h_i|\le \pi_i(1-\pi_i)\le\frac14$$
and
$$\|h\|_2\le\|h\|_1\le1.$$
Therefore,
$$\left\|\operatorname{diag}(h)-h\pi^\top-\pi h^\top \right\|_{\mathrm{op}}\le\frac52.$$
Moreover, since $Q\le1$
and
$\left\|\operatorname{diag}(\pi )-\pi \pi ^\top\right\|_{\mathrm{op}}\le\frac12,$
we can get
$$
\|\nabla^2G_\gamma(z)\|_{\mathrm{op}}\le\frac{5\gamma}{2}+\frac{\gamma-1}{2}=3\gamma-\frac12.
$$
Thus, $\nabla G_\gamma$ is globally $3\gamma-\frac12$-Lipschitz. Then, with 
$$0<\eta<\frac{2}{L_\gamma}=\frac{4}{6\gamma-1},$$
By the descent lemma,
$$G_\gamma(z_{t+1})\le G_\gamma(z_t)-\eta\left(1-\frac{L_\gamma\eta}{2}\right) \|\nabla G_\gamma(z_t)\|_2^2.$$
Since $G_\gamma$ is bounded below, summing this inequality over $t$
gives
$$\sum_{t=0}^{\infty}\|\nabla G_\gamma(z_t)\|_2^2<\infty$$
 and then 
$\|\nabla G_\gamma(z_t)\|_2\to0.$

We next characterize the stationary points. Let $\bar p$ be an
convergence point of $\{\pi_t\}$ and define
$$\bar Q=\sum_{j=1}^K\mu_j\bar \pi_j^\gamma.$$
By continuity of the gradient,
$$\bar \pi_i\left(\mu_i\bar \pi_i^{\gamma-1}-\bar Q\right)=0,\qquad\forall i\in[K].$$
Thus, every index in the support
$S=\{i:\bar \pi_i>0\}$
satisfies $\mu_i\bar \pi_i^{\gamma-1}=\bar Q.$
For any fixed support $S$, the corresponding stationary distribution is
therefore
$$\bar \pi_i=\frac{\mu_i^{-1/(\gamma-1)}}{\sum_{j\in S}\mu_j^{-1/(\gamma-1)}}\mathbf{1}\{i\in S\}.$$

Since $-(ax^\gamma+by^\gamma)$ is strictly concave for
$a>0$, $b>0$, and $\gamma>1$, any stationary distribution whose
support satisfies $|S|\ge2$ is a strict maximizer along some feasible
directions and therefore cannot be a local
minimum. Hence, the only local
minima of $ G_\gamma$ over the simplex are the vertices
$e_1,\ldots,e_K.$
By assumption, the training process will not be trapped in a local maximum. Hence, every convergence point belongs to
the finite set $\{e_1,\ldots,e_K\}$.
Then the rest of the proof is the same as Section~\ref{app:dft-proof}.
\end{proof}

\subsection{ProFit}

ProFit uses the hard mask $q_{t,i}=\mu_i\mathbf{1}\{\pi_{t,i}\ge \tau\}.$
Define
$S_t=\{i\in[K]:\pi_{t,i}\ge \tau\}.$
The exact minimizer of the masked cross-entropy loss is
$$\tilde{p}_{t+1,i}=\frac{\mu_i\mathbf{1}\{i\in S_t\}}{\sum_{j\in S_t}\mu_j}.
$$
For the theoretical simplicity, we assume that the next-step $\pi_{t+1,i}=\tilde{p}_{t+1,i}$ is the exact minimizer of the loss of the previous step. This is a simplification of the gradient descent dynamics but can help us to illustrate the theoretical insight.

\begin{theorem}[Support Collapse under ProFit]
\label{thm:profit-collapse}
Suppose that $\mu_i>0$ for every $i$, $\tau>0$, and
$S_0\neq\varnothing$. Under the exact masked population update above,
there exists a nonempty set $S_\infty\subseteq[K]$ such that
$$\pi_t\longrightarrow\frac{
\mu_i\mathbf{1}\{i\in S_\infty\}}{\sum_{j\in S_\infty}\mu_j}.$$
Moreover,
$$|S_\infty|\le \left\lfloor\frac{1}{\tau}\right\rfloor.$$
Thus, for a fixed threshold $\tau$, ProFit converges to a
$k$-hot distribution with $k$ independent of the vocabulary size.
\end{theorem}

\begin{proof}
By construction,
$$\pi_{t+1,i}=0\qquad
\text{for every }i\notin S_t.
$$
Consequently,
$$S_{t+1}\subseteq S_t.$$
The active sets therefore form a nested sequence of subsets of
$[K]$.
Furthermore, every active set satisfies
$$|S_t|\tau\le \sum_{i\in S_t}\pi_{t,i}\le 1,
$$
and hence
$$|S_t|\le \left\lfloor\frac{1}{\tau}\right\rfloor.$$
Since $S_t$ is nonempty, the normalized distribution over $S_t$
contains at least one entry no smaller than $1/|S_t|\ge \tau$.
Therefore, $S_{t+1}$ is also nonempty.

Because the sequence $S_0\supseteq S_1\supseteq\cdots$ is nested and
$[K]$ is finite, it stabilizes after finitely many iterations. That is,
there exist $t_0$ and a nonempty set $S_\infty$ such that
$$S_t=S_\infty,\qquad \forall t\ge  t_0.$$
Once the active set stabilizes, the update also stabilizes at
$$\pi_{\infty,i}=\frac{\mu_i\mathbf{1}\{i\in S_\infty\}
}{\sum_{j\in S_\infty}\mu_j}.$$
The support-size bound follows from the preceding inequality.
\end{proof}

\section{Additional Experiment Results}\label{app:additional exp}

\subsection{Ablation Study}

\subsubsection{KL Coefficient}
In this subsection, we study the effect of the KL coefficient and see whether base model merging consistently outperform different KL coefficient. 
\begin{figure}[h]
    \centering
    \includegraphics[width=\textwidth]{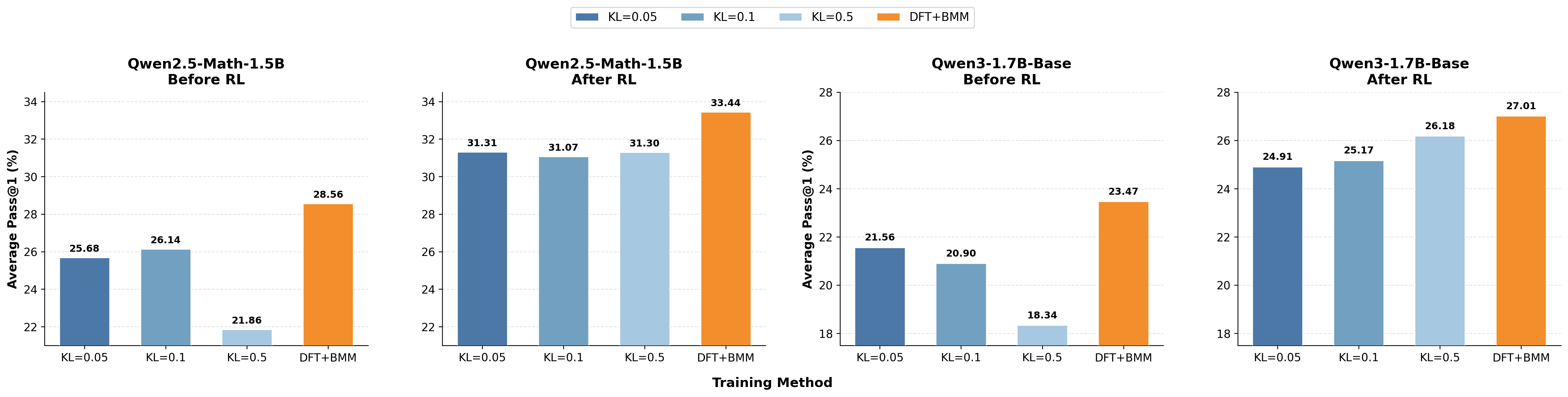}
    \caption{Ablation study of the KL coefficient before and after reinforcement learning.
    We report the average Pass@1 accuracy across AMC23, AIME24, AIME25,
    MATH-OAI, and OlympiadBench on Qwen2.5-Math-1.5B and Qwen3-1.7B-Base.
    Our method consistently achieves the best performance both before and
    after RL across the two model families.}
    \label{fig:kl_coefficient_ablation}
\end{figure}
As shown in Figure~\ref{fig:kl_coefficient_ablation}, ASFT underperforms base-model merging both before and after RL across all KL coefficients. Small coefficients, such as 0.05 and 0.1, impose weaker constraints and preserve substantially less of the base model's support than model merging. Larger coefficients like 0.5 retain broader support but make training less stable, substantially reducing Pass@1 performance before RL.

\subsubsection{Learning Rate}

We further investigate whether the benefits of base-model merging remain
consistent across different learning rates. Specifically, we train DFT
using learning rates of $1\times10^{-5}$, $2\times10^{-5}$, and
$5\times10^{-5}$, and merge each resulting checkpoint with its
corresponding base model. As shown in Table~\ref{tab:dft_lr_ablation},
base-model merging consistently improves the average Pass@1 and Pass@8
performance over the corresponding DFT checkpoint across all learning
rates and model scales. These results demonstrate that the effectiveness
of base-model merging is robust to the choice of learning rate.
\begin{table*}[h]
\centering
\caption{Learning-rate ablation for DFT and DFT+BMM on five mathematical
reasoning benchmarks. Each entry reports Pass@1 / Pass@8 accuracy (\%).
Avg. denotes the macro-average across the five benchmarks.}
\label{tab:dft_lr_ablation}

\footnotesize
\setlength{\tabcolsep}{1.0pt}
\renewcommand{\arraystretch}{1.0}

\begin{tabularx}{0.98\textwidth}{
    @{}ll
    >{\centering\arraybackslash}X
    >{\centering\arraybackslash}X
    >{\centering\arraybackslash}X
    >{\centering\arraybackslash}X
    >{\centering\arraybackslash}X
    >{\centering\arraybackslash}X
    @{}
}
\toprule

\textbf{LR}
& \textbf{Method}
& \textbf{AMC23}
& \textbf{AIME24}
& \textbf{AIME25}
& \textbf{MATH-OAI}
& \textbf{Olympiad}
& \textbf{Avg.} \\

\midrule

\multicolumn{8}{@{}l}{\textit{Qwen3-1.7B-Base}} \\

$1\times10^{-5}$
& DFT
& 26.1 / 51.5
& 1.9 / 3.3
& 0.8 / 4.7
& 53.1 / 72.6
& 18.5 / 36.2
& 20.08 / 33.66 \\

& DFT+BMM
& \textbf{32.7 / 59.9}
& \textbf{3.3 / 9.1}
& \textbf{1.5 / 7.7}
& \textbf{57.8 / 79.9}
& \textbf{22.5 / 43.7}
& \textbf{23.56 / 40.06} \\

\addlinespace[1pt]

$2\times10^{-5}$
& DFT
& 23.8 / 49.5
& 1.0 / 5.6
& 0.6 / 5.0
& 49.8 / 68.1
& 16.2 / 32.4
& 18.28 / 32.12 \\

& DFT+BMM
& \textbf{30.3 / 59.9}
& \textbf{2.3 / 12.9}
& \textbf{1.7 / 9.9}
& \textbf{55.9 / 77.1}
& \textbf{20.9 / 42.2}
& \textbf{22.22 / 40.40} \\

\addlinespace[2pt]

$5\times10^{-5}$
& DFT
& 14.7 / 33.8
& 1.5 / 7.7
& 0.2 / 1.7
& 34.4 / 52.6
& 8.6 / 21.1
& 11.88 / 23.38 \\

& DFT+BMM
& \textbf{23.9 / 45.2}
& \textbf{2.5 / 11.3}
& \textbf{1.5 / 8.2}
& \textbf{49.3 / 72.8}
& \textbf{17.9 / 36.9}
& \textbf{19.02 / 34.88} \\

\midrule

\multicolumn{8}{@{}l}{\textit{Qwen3-4B-Base}} \\

$1\times10^{-5}$
& DFT
& 33.1 / 57.8
& 6.7 / 14.2
& 1.7 / 9.8
& 63.7 / 76.8
& 28.3 / 43.5
& 26.70 / 40.42 \\

& DFT+BMM
& \textbf{45.8 / 79.5}
& \textbf{9.4 / 19.3}
& \textbf{6.7 / 22.7}
& \textbf{69.7 / 85.5}
& \textbf{32.8 / 50.6}
& \textbf{32.88 / 51.52} \\

\addlinespace[2pt]

$2\times10^{-5}$
& DFT
& 30.3 / 51.5
& \textbf{8.5} / 13.0
& 2.3 / 8.2
& 57.7 / 72.7
& 24.4 / 40.3
& 24.64 / 37.14 \\

& DFT+BMM
& \textbf{45.9 / 74.4}
& 7.9 / \textbf{17.4}
& \textbf{6.7 / 14.9}
& \textbf{67.2 / 82.8}
& \textbf{32.1 / 51.6}
& \textbf{31.96 / 48.22} \\

\addlinespace[2pt]

$5\times10^{-5}$
& DFT
& 15.0 / 27.1
& 0.0 / 0.0
& 0.2 / 1.7
& 36.1 / 52.4
& 10.6 / 22.7
& 12.38 / 20.78 \\

& DFT+BMM
& \textbf{35.6 / 65.0}
& \textbf{5.6 / 15.8}
& \textbf{3.3 / 12.7}
& \textbf{60.8 / 78.9}
& \textbf{27.3 / 45.6}
& \textbf{26.52 / 43.60} \\

\bottomrule
\end{tabularx}
\end{table*}
\subsection{Comparison with DFT with Early Stopping}

One possible interpretation of base-model merging is that it approximates early stopping by moving the fully trained model closer to its initialization. To examine this assumption, we compare DFT+BMM with intermediate DFT checkpoints. As shown in Table~\ref{tab:dftbase_early_stopping}, DFT+BMM outperforms DFT-Step100, DFT-Step200, and the final DFT model on both metrics. 

\begin{table*}[h]
\centering
\caption{Pass@1 and Pass@8 accuracy (\%) comparing DFT+BMM with DFT with learning rate, 
intermediate and final DFT checkpoints. Each entry is Pass@1 / Pass@8.
The best result in each column is highlighted in bold.}
\label{tab:dftbase_early_stopping}
\setlength{\tabcolsep}{3.8pt}
\renewcommand{\arraystretch}{1.1}
\resizebox{0.95\textwidth}{!}{%
\begin{tabular}{llcccccc}
\toprule
Model & Method & AMC23 & AIME24 & AIME25
& MATH-OAI & OlympiadBench & Avg. \\
\midrule

\multirow{4}{*}{Qwen3-1.7B-Base}

  & DFT-Step100
  & 26.3 / 53.3
  & 1.2 / 6.5
  & 1.3 / \textbf{8.4}
  & 51.5 / 71.5
  & 16.9 / 33.4
  & 19.43 / 34.62 \\

  & DFT-Step200
  & 24.4 / 53.8
  & 2.5 / \textbf{13.0}
  & 0.0 / 0.0
  & 50.3 / 71.4
  & 17.8 / 35.0
  & 18.99 / 34.64 \\

  & DFT-Final
  & 26.1 / 51.5
  & 1.9 / 3.3
  & 0.8 / 4.7
  & 53.1 / 72.6
  & 18.5 / 36.2
  & 20.09 / 33.66 \\

  & DFT+BMM
  & \textbf{32.7} / \textbf{59.9}
  & \textbf{3.3} / 9.1
  & \textbf{1.5} / 7.7
  & \textbf{57.8} / \textbf{79.9}
  & \textbf{22.5} / \textbf{43.7}
  & \textbf{23.56} / \textbf{40.06} \\

\bottomrule
\end{tabular}%
}
\end{table*}

Hence, early stopping and DFT+BMM produce fundamentally different models. Early stopping selects a model directly from the optimization trajectory, truncating both the learning of useful task directions and the magnitude of the parameter update. In contrast, DFT+BMM first obtains the complete DFT update and then interpolates the DFT model with the base model. This allows it to retain useful directions learned later in training while suppressing excessive deviation from the base model. 

\subsection{Comparison for Different Merge Coefficients}
\begin{figure}
    \centering
    \includegraphics[width=0.8\linewidth]{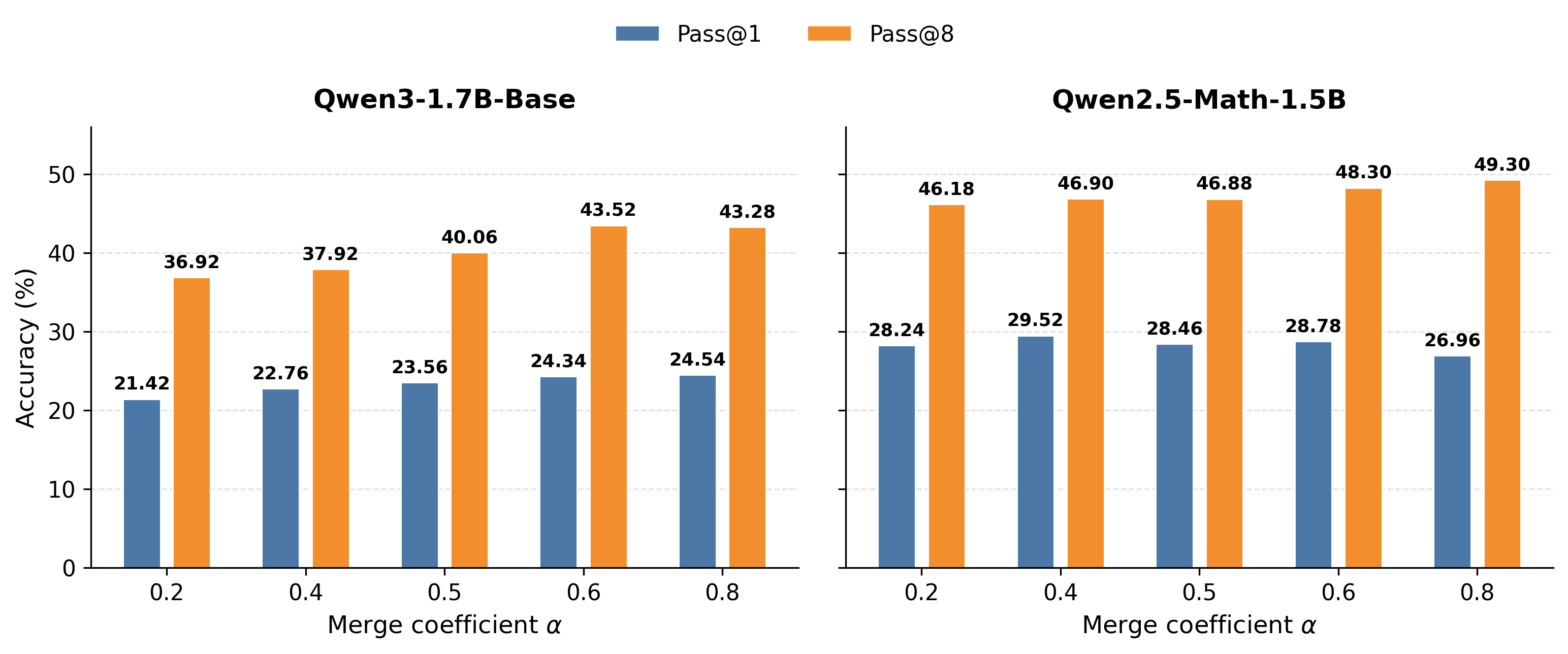}
    \caption{The Pass@1 and Pass@8 accuracy of DFT + BMM with different merging coefficient.}
    \label{fig:sweep exp}
\end{figure}

In this subsection we study whether the base model merging approach is sensitive to the merging coefficient. We choose $\alpha \in \{0.2,0.4,0.5,0.6,0.8\}$, and merge the model by 
$$\theta_{\text{final}}=\alpha \theta_{\text{base}} + (1-\alpha)\theta_{\text{DFT}}.
$$
As shown in Figure~\ref{fig:sweep exp}, 
when $\alpha$ increases, it places more weight on the base model and generally improves Pass@$k$, indicating better preservation of model diversity. For Pass@1 accuracy, $\alpha$ around $0.5$ and $0.6$ performs best. Based on these results, we use $\alpha=0.5$ throughout our experiments as a robust default, and it is robust to most of the scenarios.

\subsection{Comparison for Merging with SFT Model}
We next investigate what properties make a model a good merging partner for recent variants that over-concentrating the policy. In particular, we compare merging a DFT checkpoint with either its pretrained base model or a standard SFT checkpoint. The SFT model has higher Pass@1 and similar Pass@8 compared with the base model, and therefore serves as a useful test of whether a stronger partner necessarily leads to better merged performance.
\begin{table*}[t]
    \centering
    \caption{Pass@1 and Pass@8 accuracy (\%) comparing DFT+SFT and
    DFT+BMM model merging. Each entry is Pass@1 / Pass@8.}
    \label{tab:rl dftbase}
    \setlength{\tabcolsep}{3.8pt}
    \renewcommand{\arraystretch}{1.1}
    \resizebox{0.95\textwidth}{!}{%
    \begin{tabular}{llcccccc}
        \toprule
        Model & Method & AMC23 & AIME24 & AIME25
        & MATH-OAI & OlympiadBench & Avg. \\
        \midrule

        \multirow{2}{*}{Qwen2.5-Math-1.5B}
          & DFT+SFT
          & 35.2 / 66.9
          & 3.5 / \textbf{15.4}
          & 4.2 / 15.7
          & 58.8 / 83.5
          & 23.0 / \textbf{47.7}
          & 24.94 / 45.84 \\
          & DFT+BMM
          & \textbf{39.8} / \textbf{69.0}
          & \textbf{6.7} / 15.0
          & \textbf{7.1} / \textbf{19.2}
          & \textbf{63.5} / \textbf{84.4}
          & \textbf{25.2} / 46.8
          & \textbf{28.46} / \textbf{46.88}
             \\

        \midrule

        \multirow{2}{*}{Qwen3-1.7B-Base}
          & DFT+SFT
          & 27.2 / 58.9
          & 2.7 / \textbf{11.5}
          & \textbf{1.9} / \textbf{11.5}
          & 53.2 / 77.3
          & 20.2 / 41.9
          & 21.03 / \textbf{40.22} \\
          & DFT+BMM
          & \textbf{32.7} / \textbf{59.9}
          & \textbf{3.3} / 9.1
          & 1.5 / 7.7
          & \textbf{57.8} / \textbf{79.9}
          & \textbf{22.5} / \textbf{43.7}
          & \textbf{23.56} / 40.06
            \\

        \bottomrule
    \end{tabular}%
    }
\end{table*}
We find that merging with the stronger SFT checkpoint does not yield a clear advantage over merging with the base model, despite its substantially higher standalone Pass@1. This suggests that a strong merge partner is not determined solely by task accuracy or Pass@$k$. Retaining complementary support for diversity recovery could be more important, and base model can be a better merge partner. Moreover, merging with SFT model needs training for two times, which is much more computationally-expensive than merging with base model. 

\subsection{RL Performance by Math Benchmark}\label{app:rl performance}
In Figure~\ref{fig:rl-performance-1x4}, we show the accuracy curve averaged across five math benchmarks AMC23, AIME24, AIME25, MATH-OAI, Olympiadbench. Here, we provide detailed results for the final checkpoint at step 200. As shown in Table~\ref{tab:rl dftbase}, DFT + BMM outperforms previous baselines for 4.82-6.92 points across four different models, which illustrates the effectiveness of BMM in improving further RL performance. 
\subsection{Pass@8 Before and After RL with Varying Preference for Familiar Tokens}\label{app: pass8}
We provide the Pass@8 results for different degree of preference on familiar tokens. The experiment setup is the same as Section~\ref{sec:on-policy-accuracy-diversity}.
\begin{figure*}[t]
    \centering

    \begin{subfigure}[t]{0.32\textwidth}
        \centering
        \includegraphics[width=\linewidth]{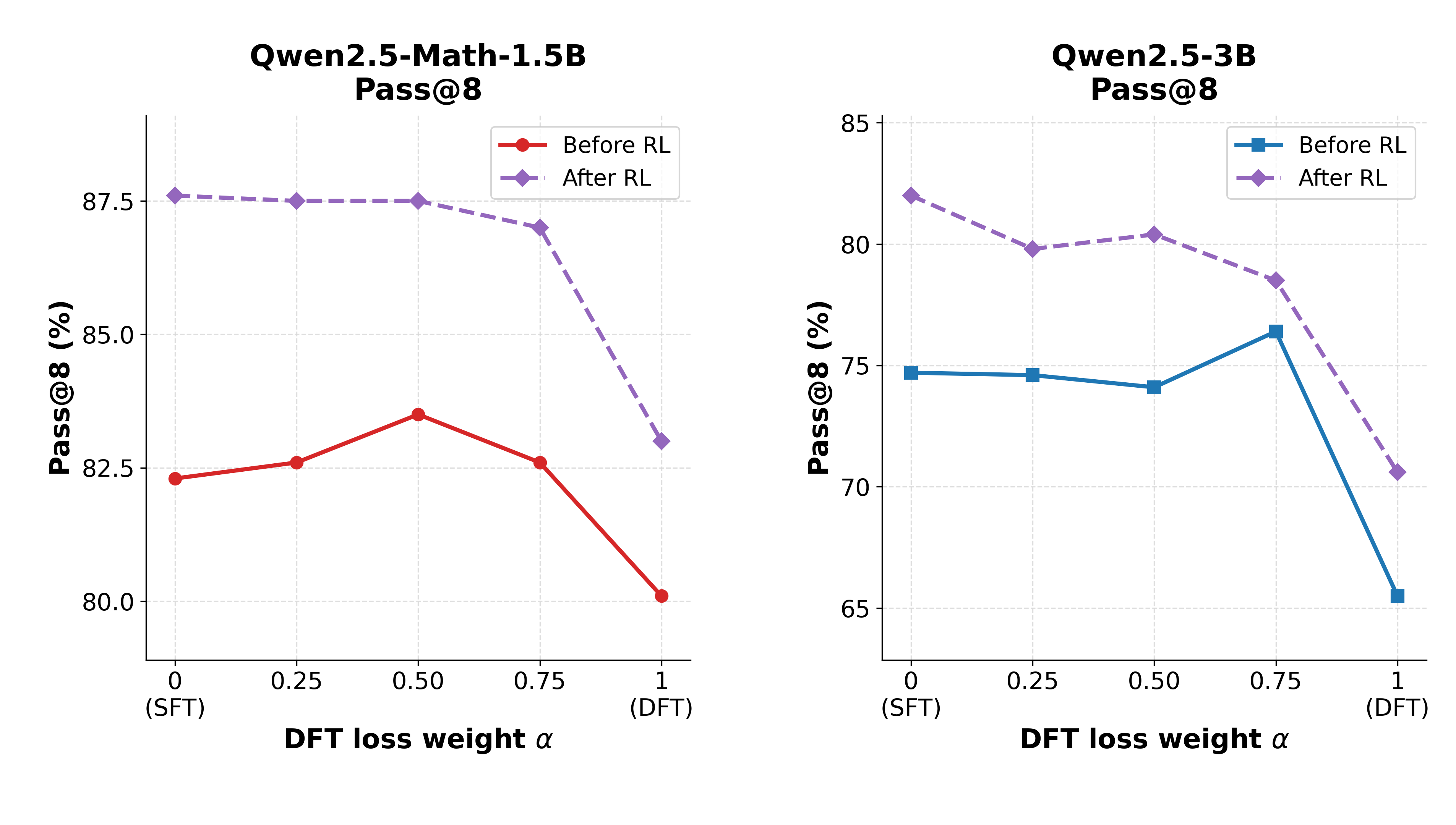}
        \caption{
            DFT-SFT with varying $\alpha$.
        }
        \label{fig:dftsft-pass8}
    \end{subfigure}
    \hfill
    \begin{subfigure}[t]{0.32\textwidth}
        \centering
        \includegraphics[width=\linewidth]{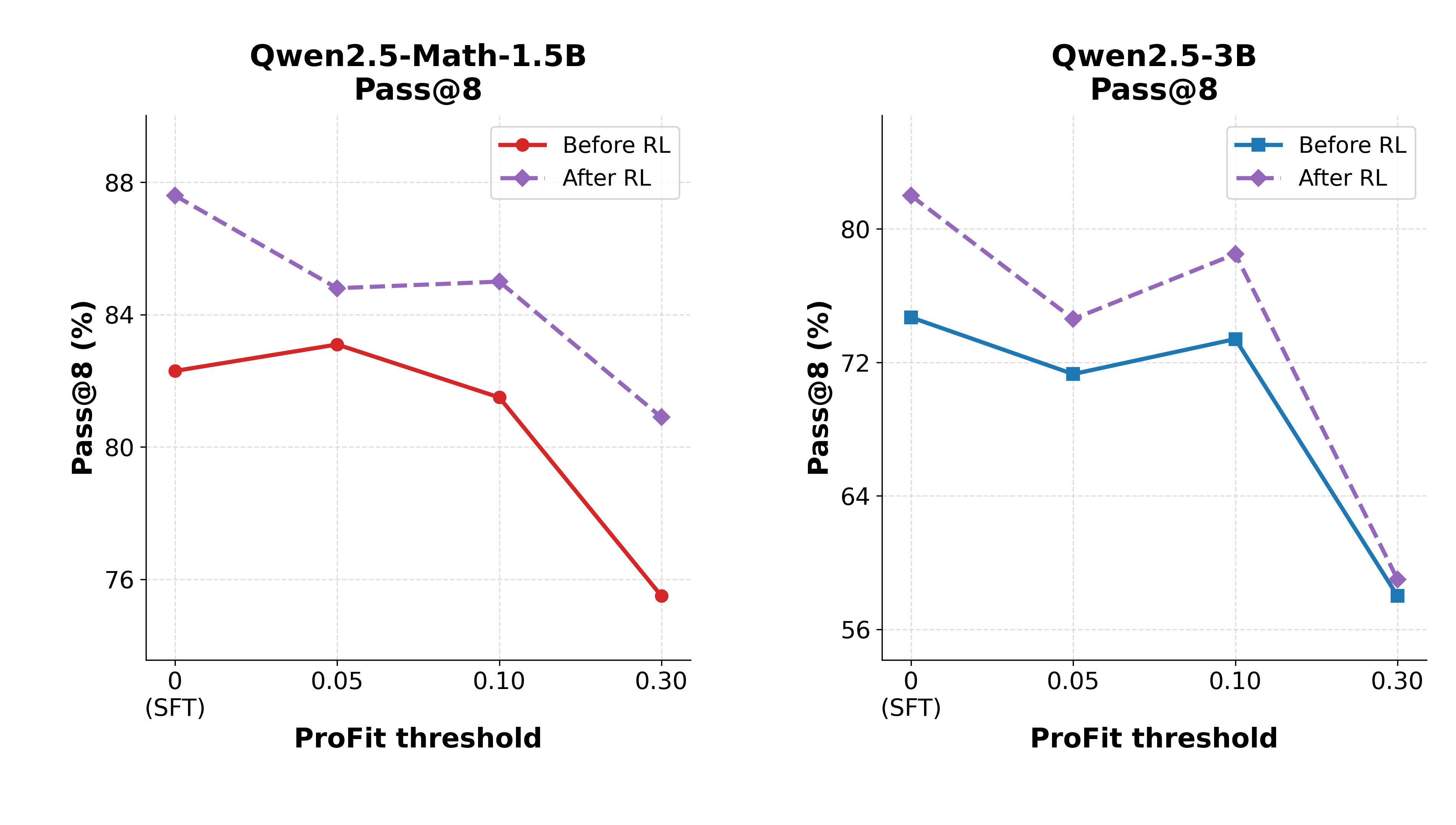}
        \caption{
            ProFit with varying threshold $\tau$.
        }
        \label{fig:profit-pass8}
    \end{subfigure}
    \hfill
    \begin{subfigure}[t]{0.32\textwidth}
        \centering
        \includegraphics[width=\linewidth]{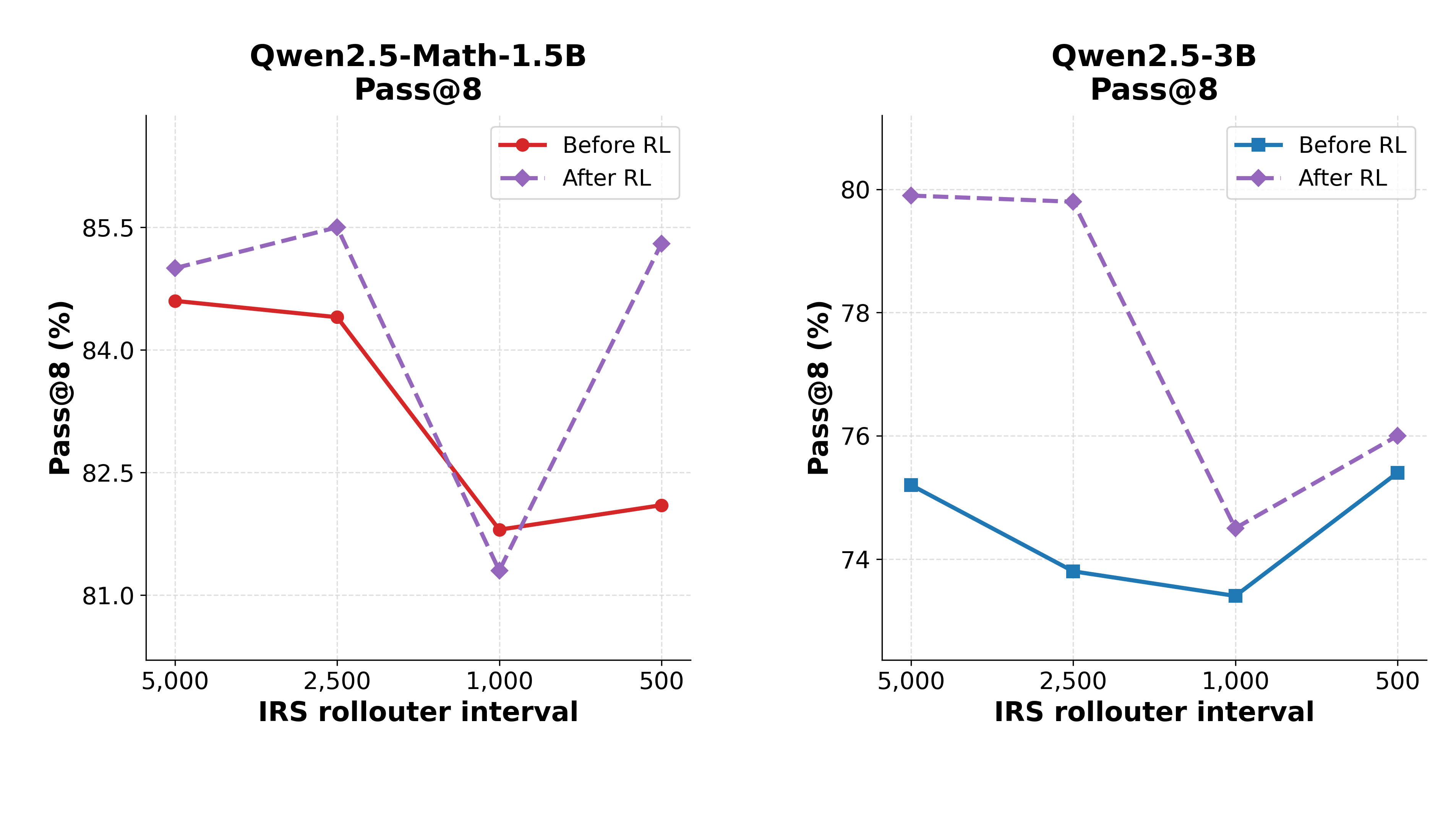}
        \caption{
            IRS with varying rollout interval.
        }
        \label{fig:opsft-pass8}
    \end{subfigure}

    \caption{
        Pass@8 before and after RL under varying strengths of
        preference for familiar tokens.
    }
    \label{fig:pass8-familiar}
\end{figure*}
Figure~\ref{fig:pass8-familiar} shows the results. Strengthening the preference for high-probability familiar tokens leads to diversity collapse, causing Pass@8 to drop substantially.

\begin{table*}[t]
    \centering
    \caption{Pass@1 accuracy (\%) at checkpoint 200 on five mathematical reasoning benchmarks. The best and second-best results within each model group are shown in bold and underlined, respectively.}
    \label{tab:rl_checkpoint200_pass1}
    \setlength{\tabcolsep}{5pt}
    \renewcommand{\arraystretch}{1.1}
    \resizebox{0.9\textwidth}{!}{%
    \begin{tabular}{llcccccc}
        \toprule
        Model & Method & AMC23 & AIME24 & AIME25 & MATH-OAI & OlympiadBench & Avg. \\
        \midrule
        \multirow{4}{*}{Qwen2.5-Math-1.5B}
          & ASFT     & 45.6 & \underline{8.5} & 4.8 & 67.5 & \underline{30.1} & 31.30 \\
          & SFT      & \underline{46.7} & 6.9 & \underline{5.4} & \underline{69.4} & \underline{30.1} & \underline{31.70} \\
          & DFT      & 39.1 & 6.9 & 4.4 & 66.5 & 27.6 & 28.90 \\
          & DFT+BMM & \textbf{48.0} & \textbf{9.6} & \textbf{6.5} & \textbf{71.7} & \textbf{32.8} & \textbf{33.72} \\
        \midrule
        \multirow{4}{*}{Qwen2.5-3B}
          & ASFT     & 26.9 & 4.6 & \textbf{1.2} & 56.5 & \underline{21.4} & 22.12 \\
          & SFT      & \underline{29.1} & \underline{5.0} & \underline{1.0} & \underline{57.5} & 20.6 & \underline{22.64} \\
          & DFT      & 26.6 & 2.3 & 0.4 & 52.6 & 18.3 & 20.04 \\
          & DFT+BMM & \textbf{34.5} & \textbf{5.8} & 0.4 & \textbf{61.4} & \textbf{23.8} & \textbf{25.18} \\
        \midrule
        \multirow{4}{*}{Qwen3-1.7B-Base}
          & ASFT     & 33.6 & 3.1 & \textbf{4.0} & \underline{60.1} & \underline{23.8} & \underline{24.92} \\
          & SFT      & \underline{34.1} & \underline{4.0} & \underline{3.8} & 58.6 & 22.5 & 24.60 \\
          & DFT      & 27.0 & 2.3 & 0.6 & 56.4 & 20.7 & 21.40 \\
          & DFT+BMM & \textbf{34.2} & \textbf{6.2} & 3.1 & \textbf{62.3} & \textbf{25.3} & \textbf{26.22} \\
        \midrule
        \multirow{4}{*}{Qwen3-4B-Base}
          & ASFT     & \underline{43.6} & \textbf{10.6} & \underline{8.5} & \underline{71.2} & \underline{33.9} & \underline{33.56} \\
          & SFT      & 37.8 & 6.7 & 5.2 & 66.8 & 30.7 & 29.44 \\
          & DFT      & 40.8 & 6.9 & 3.8 & 65.5 & 29.3 & 29.26 \\
          & DFT+BMM & \textbf{51.2} & \underline{9.2} & \textbf{9.4} & \textbf{74.2} & \textbf{36.4} & \textbf{36.08} \\
        \bottomrule
    \end{tabular}%
    }
\end{table*}

\subsection{Comparison for PriFT~\citep{wang2026prift}}
A recent SFT variant PriFT also follows DFT but weights each token by the base model's probability:
\begin{align}
\mathcal{L}_\omega(\theta)
=
-\mathbb{E}_{(x,y)\sim\mathcal{D}}
\left[
\sum_{t=1}^{T}
\text{sg}(\pi_{\text{base}}(x,y_{\le t}))
\log \pi_\theta(y_t\mid x,y_{<t})
\right], \label{eq:prift}
\end{align}
Table~\ref{tab:prift_vs_dftbmm_pass1} shows the comparison results. On Qwen2.5-math-1.5B and Qwen2.5-3B, DFT + BMM has both higher post-SFT accuracy and RL performance. For Qwen3-1.7B-Base, DFT+BMM has slightly higher post-SFT accuracy with almost same RL performance. Moreover, PriFT needs to additionally load a reference policy during training, which has higher memory cost than DFT+BMM.

\section{Experiment Details}
\label{app:detail}
\begin{table}[h]
    \centering
    \caption{Pass@1 accuracy (\%) of PriFT and DFT + BMM before and after
    GRPO training on math benchmarks.}
    \label{tab:prift_vs_dftbmm_pass1}
    \fontsize{8pt}{9pt}\selectfont
    \setlength{\tabcolsep}{4pt}
    \renewcommand{\arraystretch}{0.95}
    \begin{tabularx}{0.8\linewidth}{
        @{}>{\raggedright\arraybackslash}X*{6}{c}@{}
    }
        \toprule
        Method & AMC23 & AIME24 & AIME25 & MATH500 & Olym. & Avg. \\
        \midrule
        \multicolumn{7}{@{}l}{\textit{Qwen2.5-Math-1.5B}} \\
        PriFT
          & 38.3 & 6.0 & 4.2 & 61.7 & \textbf{25.3} & 27.10 \\
        DFT + BMM
          & \textbf{39.8} & \textbf{6.7} & \textbf{7.1} & \textbf{63.5} & 25.2 & \textbf{28.46} \\
        \cmidrule(l){1-7}
        PriFT + GRPO
          & 45.3 & 7.3 & \textbf{6.9} & 65.3 & 28.9 & 30.74 \\
        DFT + BMM + GRPO
          & \textbf{48.0} & \textbf{9.6} & 6.5 & \textbf{71.7} & \textbf{32.8} & \textbf{33.72} \\
        \midrule
        \multicolumn{7}{@{}l}{\textit{Qwen2.5-3B}} \\
        PriFT
          & 21.7 & 2.5 & \textbf{0.8} & 50.4 & 17.6 & 18.60 \\
        DFT + BMM
          & \textbf{26.7} & \textbf{3.1} & \textbf{0.8} & \textbf{52.4} & \textbf{20.9} & \textbf{20.78} \\
        \cmidrule(l){1-7}
        PriFT + GRPO
          & 31.1 & 5.2 & \textbf{2.3} & 59.1 & 23.6 & 24.26 \\
        DFT + BMM + GRPO
          & \textbf{34.5} & \textbf{5.8} & 0.4 & \textbf{61.4} & \textbf{23.8} & \textbf{25.18} \\
        \midrule
        \multicolumn{7}{@{}l}{\textit{Qwen3-1.7B-Base}} \\
        PriFT
          & 30.5 & 2.5 & \textbf{2.7} & 56.0 & 21.1 & 22.56 \\
        DFT + BMM
          & \textbf{32.7} & \textbf{3.3} & 1.5 & \textbf{57.8} & \textbf{22.5} & \textbf{23.56} \\
        \cmidrule(l){1-7}
        PriFT + GRPO
          & \textbf{35.0} & \textbf{6.5} & \textbf{3.5} & 61.8 & 24.5 & \textbf{26.26} \\
        DFT + BMM + GRPO
          & 34.2 & 6.2 & 3.1 & \textbf{62.3} & \textbf{25.3} & 26.22 \\
        \bottomrule
    \end{tabularx}
    \vspace{-0.8em}
\end{table}

Table~\ref{tab:math_code_experiment_details} summarizes the main
hyperparameters used for training and evaluation.

\begin{table*}[h]
\centering
\caption{Hyperparameters for math reasoning and code generation experiments.}
\label{tab:math_code_experiment_details}
\setlength{\tabcolsep}{6pt}
\small
\renewcommand{\arraystretch}{1.08}
\begin{tabularx}{\textwidth}{
    @{}l>{\centering\arraybackslash}X>{\centering\arraybackslash}X@{}
}
\toprule
Hyperparameter
& \textbf{Math Reasoning}
& \textbf{Code Generation} \\
\midrule

\multicolumn{3}{@{}l}{\textit{Indirect on-policy training (SFT, DFT, ProFit, TALR)}} \\
Effective batch size
& 32 & 32 \\
Learning rate
& $1\times10^{-5}$ & $1\times10^{-5}$ \\
Training data size
& 10000 & 10000 \\
Maximum sequence length
& 4096 & 2048 \\
LR scheduler
& Linear & Cosine \\
Warmup ratio
& 0 & 0.05 \\
Precision
& FP16 & FP16 \\
\midrule

\multicolumn{3}{@{}l}{\textit{IRS}} \\
Effective batch size
& 32 & 32 \\
Learning rate
& $1\times10^{-5}$ & $1\times10^{-5}$ \\
Training data size
& 5000 & 5000 \\
Chunk size
& 500 prompts & 500 prompts \\
Rollouts per prompt
& 8 & 8 \\
Maximum completion length
& 2048 & 2048 \\
Rollout temperature
& 0.7 & 0.7 \\
LR scheduler
& Constant & Constant \\
Precision
& BF16 & BF16 \\
\midrule

\multicolumn{3}{@{}l}{\textit{Reinforcement learning}} \\
Effective batch size
& 64 & 64 \\
Learning rate
& $1\times10^{-6}$ & $1\times10^{-6}$ \\
Training steps
& 200 & 400 \\
Rollouts per prompt
& 8 & 8 \\
Maximum completion length
& 2048 & 2048 \\
Mask truncated responses
& \texttt{True} & \texttt{True} \\
Rollout temperature
& 1.0 & 1.0 \\
LR scheduler
& Cosine decay & Cosine decay \\
Warmup
& 10 steps & 10 steps \\
Precision
& BF16 & BF16 \\
\midrule

\multicolumn{3}{@{}l}{\textit{Evaluation}} \\
Number of generations
& 16 per problem & 16 per problem \\
Maximum completion length
& 4096 & 2048 \\
Sampling temperature
& 0.7 & 0.7 \\
Precision
& BF16 & BF16 \\
\bottomrule
\end{tabularx}
\end{table*}

\end{document}